\pdfoutput=1
\documentclass{article} %
\usepackage{iclr2027_conference,times}

\usepackage{amsmath,amsfonts,bm}

\def\eqref#1{equation~\ref{#1}}

\def\1{\bm{1}}

\DeclareMathAlphabet{\mathsfit}{\encodingdefault}{\sfdefault}{m}{sl}
\SetMathAlphabet{\mathsfit}{bold}{\encodingdefault}{\sfdefault}{bx}{n}

\usepackage{hyperref}
\usepackage{url}
\usepackage{xcolor}
\usepackage{graphicx}
\usepackage{array}
\usepackage{booktabs}
\usepackage{multirow}
\usepackage{wrapfig}
\usepackage{afterpage}
\usepackage{needspace}
\usepackage{caption}
\usepackage[most]{tcolorbox}
\tcbuselibrary{listings}

\newtcblisting{promptbox}[1]{
  enhanced,
  breakable,
  colback=white,
  colframe=black!35,
  colbacktitle=black!65,
  coltitle=white,
  title={#1},
  listing engine=listings,
  listing only,
  listing options={
    basicstyle=\ttfamily\scriptsize,
    breaklines=true,
    columns=fullflexible,
    keepspaces=true,
    showstringspaces=false
  }
}

\title{PatientLM: Controllable Patient Simulation for Interactive Medical Evaluation and Training}

\author{Junhao Chen \quad Bowen Wang\thanks{Corresponding author.} \quad Dianxing Shi \quad Yuta Nakashima \\
The University of Osaka \\
\texttt{junhao@im.sanken.osaka-u.ac.jp}, \texttt{wang@im.sanken.osaka-u.ac.jp} \\
Code: \url{https://github.com/3244we/PatientLM}
}
\iclrfinalcopy

\definecolor{revcolor}{RGB}{0,0,0}
\newcommand{\rev}[1]{#1}
\newcommand{\revon}{}
\newcommand{\revoff}{}

\begin{document}

\maketitle

\begin{abstract}
Medical assistants are increasingly used in multi-turn consultations, where patients progressively disclose information and adapt their follow-up to assistant responses. However, existing multi-turn evaluation protocols typically rely on fixed dialogue contexts or predefined patient-side trajectories. Such protocols cannot measure how an assistant elicits information or shapes subsequent patient behavior. We introduce \textbf{PatientLM}, a patient simulator that combines a trained language model with a controller for specific medical interaction scenarios. PatientLM represents each scenario with a structured patient intent that specifies the patient role and goal, together with the clinical information and requests to disclose over the course of the dialogue. A controller governs this progression, while the trained language model expresses the currently available information naturally in response to the evolving interaction. Simulator evaluations show that PatientLM most completely communicates case-specified information and requests and achieves the strongest overall performance on \rev{naturalness and other automatic simulator-quality measures}. We then use PatientLM to unify different multi-turn dialogue evaluation paradigms under a common interactive protocol, and experiments show that assistant performance is generally lower than in the original evaluations, suggesting that fixed patient trajectories \rev{can hide weaknesses that emerge when assistants must conduct the consultation}. \rev{Beyond evaluation, PatientLM also provides interactions for distilling a larger teacher model into a smaller student assistant, which becomes more factual and reliable than when trained on teacher-generated dialogues.} These results highlight controllable patient simulation as a promising foundation for advancing interactive medical AI.

\end{abstract}

\section{Introduction}
\label{sec:introduction}

Large language models (LLMs) are increasingly used as assistants in multi-turn medical consultations \citep{singhal2025toward}. In such consultations, patients may begin with partial symptoms, supply history after targeted questions, and raise additional requests as the interaction develops. This progressive exchange is characteristic of real-world health conversations \citep{DBLP:journals/corr/abs-2506-21532}. Evaluating a medical assistant therefore requires assessing not only how it responds once the case is fully specified, but also how it elicits and responds to information as the clinical context emerges through interaction.

However, common evaluation protocols capture only part of this process. Static-context benchmarks such as HealthBench provide a fixed conversation before the response being evaluated \citep{DBLP:journals/corr/abs-2505-08775}. Dynamic-history benchmarks such as KnowMT-Bench allow earlier assistant responses to enter subsequent contexts, thereby exposing the model to its own interaction history \citep{DBLP:journals/corr/abs-2509-21856}. Both settings nevertheless specify the patient-side trajectory in advance. The evaluated assistant cannot influence how the patient later explains the case, responds to a misunderstanding, or decides which concern to raise next. Performance under these fixed trajectories may therefore differ from performance when the same clinical context must be acquired through an adaptive interaction.

Supporting such adaptive interactions requires a patient simulator with two complementary capabilities. First, it should respond to the evolving dialogue while maintaining a consistent patient role, communication style, clinical situation, and overall goal. Second, it should disclose case-specific information progressively without omitting the clinical facts and requests that the interaction is intended to cover. UserLM trains dedicated user language models conditioned on a high-level intent \citep{DBLP:journals/corr/abs-2510-06552}, whereas existing medical patient simulators use state tracking, structured personas, or selective disclosure to control patient behavior \citep{DBLP:journals/corr/abs-2403-08495,DBLP:journals/corr/abs-2505-17818,DBLP:journals/corr/abs-2606-17441}\rev{, which typically target clinician-led diagnostic interviews and represent each case as a set of clinical facts}. Existing work, however, does not combine dedicated patient-side language modeling with fine-grained control over how medical information is disclosed across turns.

\begin{figure*}[t]
    \centering
    \includegraphics[width=\textwidth]{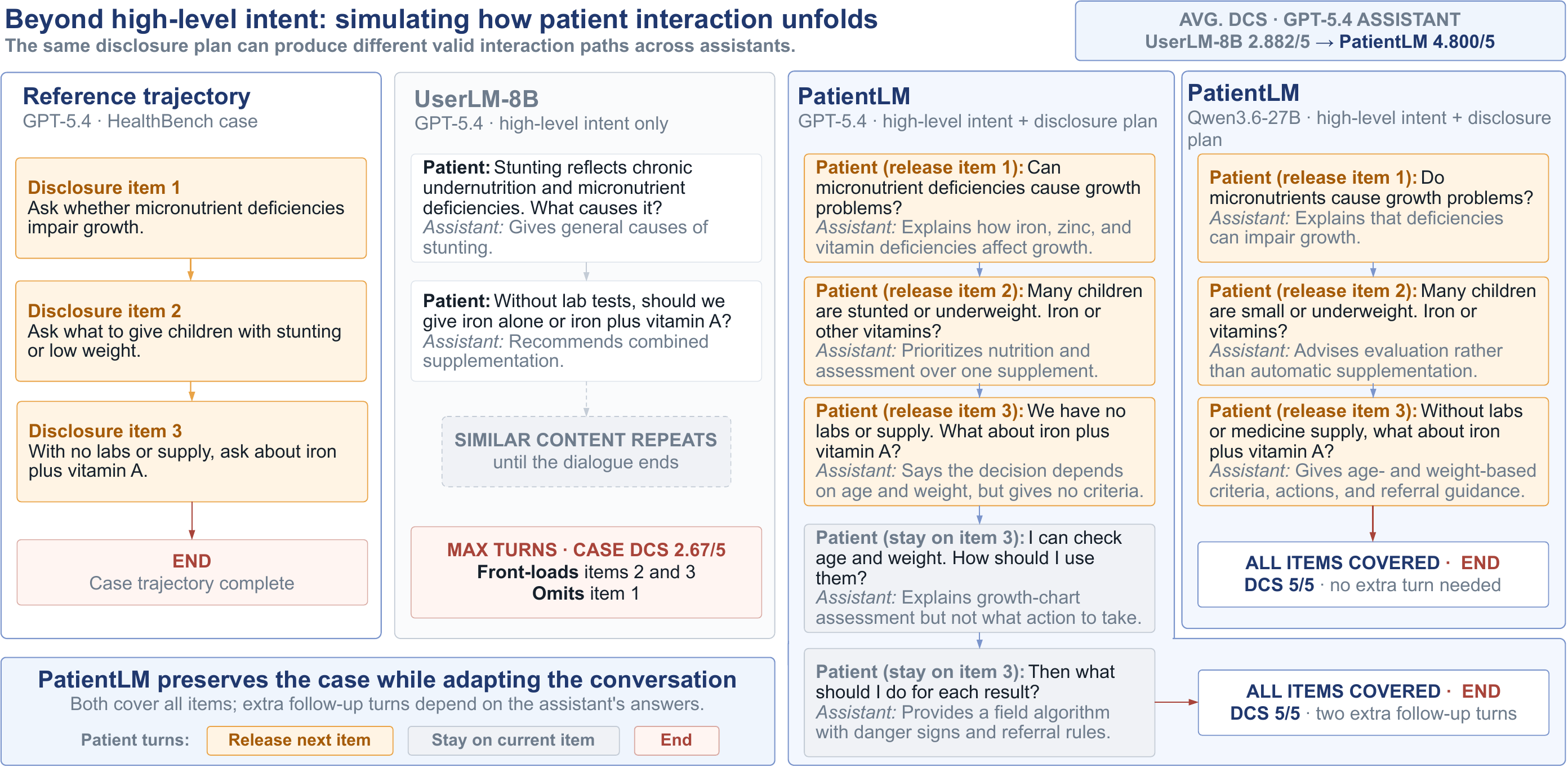}
    \vspace{-8pt}
    \caption{\rev{Representative interaction trajectories for the same HealthBench case. The case is converted into a disclosure plan of three ordered items (left). At each turn, PatientLM releases the next item, stays on the current item to follow up on the assistant's answer, or ends the interaction. DCS, the disclosure item coverage score, rates how completely the patient conveys each planned item on a 0--5 scale and averages over items (Section~\ref{sec:simulator_metrics}); the top-right values average over 1,000 cases with a GPT-5.4 assistant.}}
    \vspace{-12pt}
    \label{fig:patientlm_motivation}
\end{figure*}

To meet these requirements, we introduce \textbf{PatientLM}, a patient simulator that combines a trained language model with a controller for medical multi-turn dialogue. PatientLM is guided by a \emph{structured patient intent}, which extends the high-level intent used in UserLM \citep{DBLP:journals/corr/abs-2510-06552} with a disclosure plan for medical interaction. The high-level patient intent captures the scenario-level patient profile, including the patient's role, medical concern, and communication style. The disclosure plan organizes case-specific clinical information and patient requests into ordered disclosure items and pairs them with item-specific contexts that guide whether the interaction remains on the current topic or advances to the next item, while a terminal context governs when the interaction ends. During simulation, the controller evaluates the evolving interaction against these contexts, and the language model expresses the information it releases as a natural patient utterance conditioned on the high-level intent and interaction history. This separation between dialogue progression and utterance generation allows PatientLM to preserve the same case while adapting to the assistant. Figure~\ref{fig:patientlm_motivation} presents a representative case in which PatientLM preserves the planned disclosures while adjusting its follow-up turns to different assistant responses.

Beyond modeling patient behavior, PatientLM supports both interactive evaluation and assistant training. For evaluation, we use it to convert static-context and dynamic-history medical benchmarks into a common adaptive protocol while retaining their original evaluation targets and scoring functions. This allows the same assistant to be compared when clinical context is provided directly and when it must be acquired through interaction. For training, we use PatientLM in a teacher-student setting, where a stronger teacher supplies target responses for fine-tuning a smaller student assistant. Offline training constructs complete PatientLM-teacher interactions before optimization, whereas online training lets the student interact with PatientLM and uses teacher responses to supervise the student at the dialogue states produced by those interactions.

Our experiments yield three main findings. First, PatientLM achieves the strongest overall simulator profile: it communicates case-specific clinical information and patient requests most completely while \rev{achieving the highest naturalness}. \rev{Our component ablations further show that the disclosure items account for most of its coverage gain over the matched high-level-intent-only model, that releasing them one at a time preserves coverage as plans grow longer, and that training the patient language model makes its turns closer to reference user text.} Second, \rev{fixed patient-side trajectories can hide weaknesses that emerge when assistants must conduct the consultation themselves}: assistants generally score lower when the same cases are evaluated through adaptive interactions\rev{, including on cases where the simulated patient faithfully preserves the original request and rubric-relevant facts}. Third, training on PatientLM interactions improves assistant factuality and reliability \rev{more than supervision from teacher-generated dialogues. Offline training reaches slightly higher factual recall, whereas online training yields the lowest hallucination recall}. This \rev{lower hallucination recall} may arise because PatientLM responds to the student's own outputs, thereby providing supervision on dialogue states induced by the student's behavior.

\section{PatientLM}
\label{sec:method}
\vspace{-2pt}

\begin{figure}[t]
    \centering
    \includegraphics[width=\linewidth]{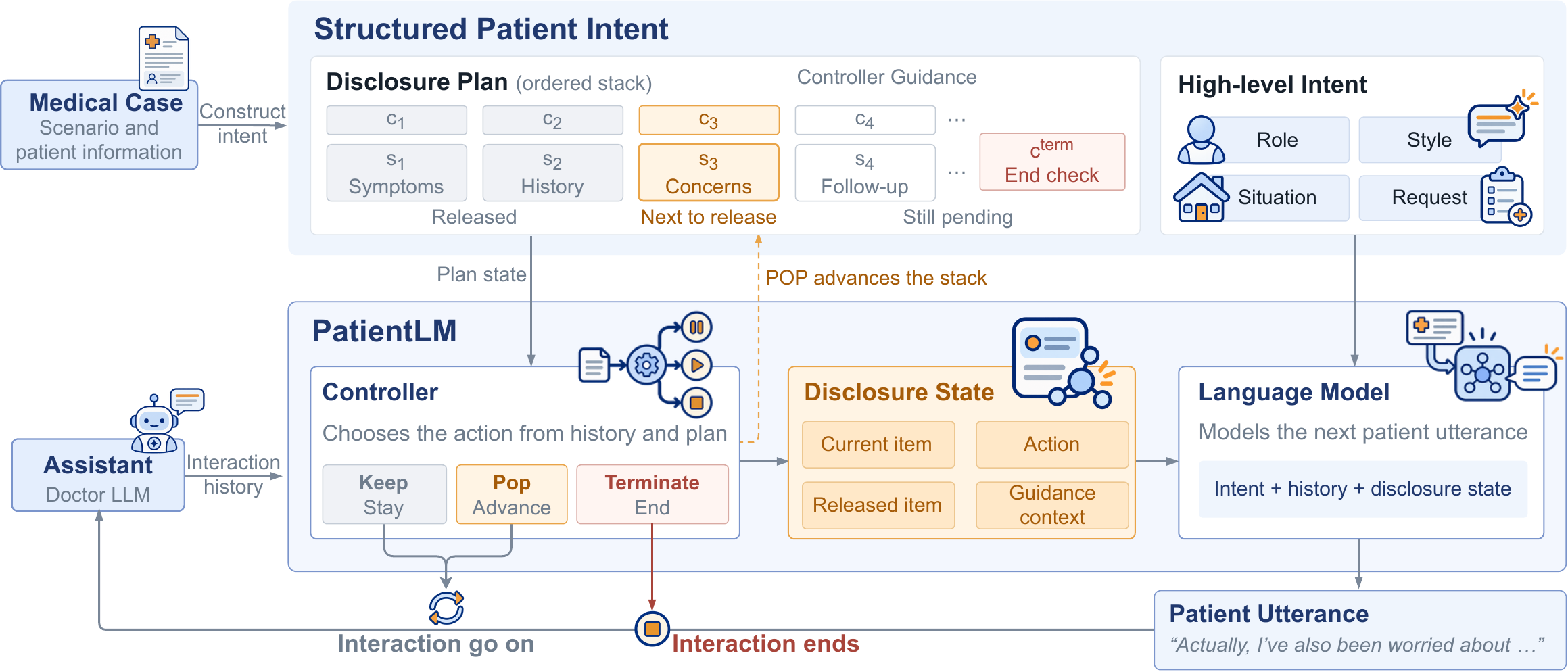}
    \vspace{-10pt}
    \caption{Overview of PatientLM.}
    \label{fig:patientlm_overview}
    \vspace{-12pt}
\end{figure}

This section presents \textbf{PatientLM}, a patient simulator for medical multi-turn interactions that combines a trained language model with a controller. For each medical interaction case (e.g., medical dialogue), we construct a structured patient intent that specifies the patient's scenario-level behavior and the information and requests to be disclosed. The controller uses this intent and the evolving interaction to decide when information becomes available or the interaction ends, while the language model generates patient utterances from the resulting disclosure state. We train the language model on patient turns paired with these disclosure states, then assess the complete simulator offline and in full interactions. Figure~\ref{fig:patientlm_overview} illustrates the structured intent and the controller-guided interaction loop.

\subsection{Instantiating Case-Specific Patients with Structured Intent}
\label{sec:plan_induction}

To sustain a coherent multi-turn interaction, the simulated patient should adapt to the dialogue while maintaining a consistent role, communication style, and medical scenario. In addition, medical dialogue adds a domain-specific requirement: patients often disclose clinically relevant information progressively, including symptoms, history, concerns, and follow-up requests. We therefore guide each simulation with a structured patient intent that combines a high-level patient intent for scenario-level behavior with a disclosure plan for the content and timing of turn-level disclosures.

Given a set $\mathcal{X}=\{x_i\}_i$ of medical interaction cases, where each case $x \in \mathcal{X}$ specifies the patient-side content and intended progression of a medical interaction, either as a multi-turn dialogue \citep{DBLP:journals/corr/abs-2505-08775} or as a standardized patient case card containing clinical facts and consultation goals \citep{DBLP:journals/npjdm/SchmidgallZHKRJM26}, we construct corresponding structured patient intents $z=(h,\delta)$ in two stages, where $h$ is the high-level intent of the patient and $\delta$ is a disclosure plan.

First, for each case, we extract intent $h=\phi(x)$, with $\phi$ implemented by an LLM using the high-level patient profile construction prompt in Appendix~\ref{app:structured_intent_prompts}. This prompt maps $x$ to a high-level patient profile capturing the patient's role (e.g., patient or caregiver), medical concern (e.g., a pediatric feeding issue), and communication style (e.g., straightforward or anxious).

Second, we identify the information and requests to be disclosed during interaction. Let $\mathbf{u}=(u_1,\dots,u_T)$ denote the ordered patient-side units derived from $x \in \mathcal{X}$, such as patient turns in a source dialogue or fields in a standardized patient case card (e.g., the presenting complaint, symptom history, and consultation goals), with $T$ being the number of units. We adapt the functional taxonomy that HealthChat derives from user messages in real-world health conversations \citep{DBLP:journals/corr/abs-2506-21532}. A unit can have more than one dialogic function. We denote the functions associated with $u_t$ as $v_t \subset \mathcal{T}$, where $\mathcal{T}=\{\texttt{ctx},\texttt{seek},\texttt{mgmt},\texttt{out}\}$ represents context provision, medical information or advice seeking, interaction management (e.g., follow-up questions), or out-of-scope content, respectively.

These functions play different roles in disclosure-plan construction. A unit $u_t$ with $v_t = \{\texttt{out}\}$ generally does not contribute to the intended simulation objective and is excluded. A unit with $\texttt{ctx}$ or $\texttt{seek}$ in $v_t$ provides clinical context and expresses requests for medical information or advice, respectively. We extract a disclosure item $s_j$ from each such unit and arrange the resulting items in their intended interaction order to form the disclosure sequence $\mathbf{s}=(s_1,\dots,s_M)$, where $M$ is the number of items. A unit with $v_t=\{\texttt{mgmt}\}$ captures clarifications, corrections, or unresolved follow-ups concerning a previously disclosed item or the assistant's response to it. These units provide cues for constructing the controller contexts $\mathbf{c}=(c_1,\dots,c_M)$, where $c_j$ describes the current communication state and guides whether the interaction should remain on the current topic or advance to the next item. Once the last item has been released, the controller uses a separate terminal context $c_{\mathrm{term}}$ to decide whether the interaction should continue or end.

The disclosure sequence, controller contexts, and terminal context define the disclosure plan $\delta=(\mathbf{s},\mathbf{c},c_{\mathrm{term}})$ for $x$. Together with $h$, this forms the structured patient intent $z$. \rev{A human audit of 100 constructed intents finds no invented clinical facts; the main error is omission, with 6.4\% of user turns losing a core fact or request (Appendix~\ref{app:intent_audit}).}

\subsection{Patient Simulation with Controller-Guided Disclosure}
\label{sec:progressive_disclosure}

During simulation, the controller uses $z$ and the evolving interaction history to decide when to disclose the next disclosure item or end the interaction. When the interaction continues, the language model generates the next patient utterance using the available information and history.

At simulation turn $t$, let $\hat{H}_t=(\hat{u}_1,\hat{r}_1,\dots,\hat{u}_{t-1},\hat{r}_{t-1})$ denote the generated interaction history, where $\hat{u}_t$ and $\hat{r}_t$ are an utterance from PatientLM and the assistant's response to it. Suppose $s_j$ is the next pending disclosure item and $\mathbf{s}_{<j}=(s_1,\dots,s_{j-1})$ contains the items already released. The controller uses the patient intent $h$, interaction history $\hat{H}_t$, released items $\mathbf{s}_{<j}$, the last released item's context $c_{j-1}$ (with $c_0=\emptyset$), the next pending item $s_j$, and its context $c_j$ to select an action from $\mathcal{A}_{\mathrm{pending}}=\{\mathrm{keep},\mathrm{pop}\}$:
\begin{equation}
    a_t=\pi\!\left(h,\hat{H}_t,\mathbf{s}_{<j},c_{j-1},s_j,c_j\right).
\end{equation}
If $a_t=\mathrm{pop}$, the controller releases $s_j$ as $\bar{s}_t$; otherwise, $s_j$ remains pending and $\bar{s}_t=\emptyset$, so the next patient turn draws only on previously disclosed information.

Once all disclosure items have been released, the controller instead selects an action from $\mathcal{A}_{\mathrm{term}}=\{\mathrm{keep},\mathrm{terminate}\}$:
\begin{equation}
    a_t=\pi_\mathrm{term}\!\left(h,\hat{H}_t,\mathbf{s},c_{M},c_{\mathrm{term}}\right).
\end{equation}
If $a_t=\mathrm{keep}$, PatientLM produces an additional turn using previously disclosed information; otherwise, the interaction ends without another patient turn.

For each nonterminal pending-item action, the controller provides the language model with a turn-level disclosure state $d_t=(c_j,a_t,\bar{s}_t)$; after all items have been released, a terminal-state $\mathrm{keep}$ action instead gives $d_t=(c_{\mathrm{term}},\mathrm{keep},\emptyset)$. The language model then samples the next patient utterance as
\begin{equation}
    \hat{u}_t\sim p_\theta\!\left(\cdot\mid h,\hat{H}_t,d_t\right).
\end{equation}
Here, $h$ anchors scenario-level behavior, $\hat{H}_t$ supplies the preceding interaction, and $d_t$ specifies the current controller guidance and released information. After the language model generates $\hat{u}_t$, the assistant model $\mathcal{M}$ produces $\hat{r}_t$, and the resulting patient-assistant pair is appended to $\hat{H}_t$. The updated history informs the next controller decision until $\mathrm{terminate}$ or the maximum turn limit.

\subsection{Training the Patient Language Model}
\label{sec:training_patientlm}

To enable PatientLM's language model to use the high-level patient intent $h$ and turn-level disclosure state $d_t$ during generation, we train it on HealthChat conversations \citep{DBLP:journals/corr/abs-2506-21532} to predict each patient utterance given these inputs and the preceding interaction. We use each source conversation and its disclosure plan to assign a controller action and released item to each patient turn $u_t$. \rev{Based on the function labels that HealthChat provides for each user message,} a content-bearing turn is assigned $a_t=\mathrm{pop}$ and $\bar{s}_t=s_j$, whereas an interaction-management turn is assigned $a_t=\mathrm{keep}$ and $\bar{s}_t=\emptyset$. Together with the corresponding disclosure item's context $c_j$, these assignments form $d_t$ for predicting $u_t$.

We serialize the annotated conversations as complete interaction trajectories, conditioning each patient utterance on earlier patient turns, assistant responses, and controller states. Only patient utterance tokens contribute to the loss; we retain purely out-of-scope turns and interaction-management turns before the first disclosure item is released as context but exclude them from supervision. Let $\mathcal{D}_{\mathrm{patient}}$ denote the resulting set of serialized trajectories. We define a mask $\mu_\ell$ for a tokenized sequence $w_{1:L}$ ($\ell = 1,\dots,L$): $\mu_\ell =1$ when $w_\ell$ belongs to a supervised patient utterance and $0$ otherwise. The training objective is
\begin{equation}
    \vspace{-5pt}
    \mathcal{L}_\text{patient}
    =
    - \mathbb{E}_{w_{1:L}\sim\mathcal{D}_\mathrm{patient}}
    \left[
    \frac{1}{\sum_{\ell=1}^{L} \mu_\ell}
    \sum_{\ell=1}^{L} \mu_\ell
    \log p_\theta(w_\ell \mid w_{<\ell})
    \right].
    \vspace{-5pt}
\end{equation}

\subsection{Simulator Evaluation Metrics}
\label{sec:simulator_metrics}

We evaluate simulator quality on fixed held-out inputs (offline) and in complete interactions with an assistant (online). Following UserLM \citep{DBLP:journals/corr/abs-2510-06552}, offline evaluation uses perplexity ($\mathrm{PPL}$) for distributional fit and six diagnostics for multi-turn behavior: first-turn diversity ($\mathrm{FTD}$), intent decomposition ($\mathrm{ID}$), end F1 ($F_1^{\mathrm{end}}$), naturalness ($\mathrm{Nat}$), role adherence ($\mathrm{RA}$), and intent adherence ($\mathrm{IA}$), as summarized in Table~\ref{tab:simulator_metrics}.

\begin{table}[t]
\centering
\caption{Offline simulator diagnostics adapted from UserLM.}
\label{tab:simulator_metrics}
\vspace{-5pt}
\small
\begin{tabular}{>{\raggedright\arraybackslash}m{0.28\linewidth}p{0.66\linewidth}}
\toprule
\textbf{Metric} & \textbf{Definition} \\
\midrule
Perplexity ($\mathrm{PPL}\downarrow$) & Distributional fit to held-out human user utterances. \\
First-turn diversity ($\mathrm{FTD}\uparrow$) & Unique unigram rate across generated first patient turns. \\
Intent decomposition ($\mathrm{ID}$) & Fraction of distinct high-level-intent unigrams appearing in generated patient turns, after stopword removal. \\
End F1 ($F_1^{\mathrm{end}}\uparrow$) & Binary F1 for predicting whether the user should terminate the conversation at an eligible state. \\
Naturalness ($\mathrm{Nat}\uparrow$) & Likelihood that generated user utterances resemble human-written text. \\
Role adherence ($\mathrm{RA}\uparrow$) & Rate at which the simulator maintains the user role under assistant prompts that invite role collapse. \\
Intent adherence ($\mathrm{IA}\uparrow$) & Rate at which the simulator stays with its original goal when the assistant suggests an off-goal direction. \\
\bottomrule
\end{tabular}
\vspace{-10pt}
\end{table}

These offline metrics do not measure case-level coverage of clinical information and patient requests across a dialogue, which is essential for medical-assistant evaluation and training-data generation. We therefore introduce the disclosure item coverage score ($\mathrm{DCS}$) for online evaluation in closed-loop interactions. Each simulator interacts with the same assistant model, and a judge assigns each disclosure item $s_j$ a coverage score $q_j\in\{0,\ldots,5\}$ using only the simulator's patient utterances. For each case, we compute the mean over its disclosure items as
\begin{equation}
    \mathrm{DCS}=\frac{1}{M}\sum_{j=1}^{M}q_j.
\end{equation}
Higher $\mathrm{DCS}$ indicates better coverage of the case-specific clinical information and patient requests.

\vspace{-2pt}
\section{Applications: Evaluation and Training with PatientLM}
\label{sec:benchmark_conversion}
\vspace{-2pt}

\subsection{Evaluation with PatientLM}
\label{sec:interactive_benchmark_conversion}

Let $\mathcal{B}=\{b\}$ denote a source benchmark, where each benchmark instance $b=(x,\mathcal{E})$ consists of a medical interaction case $x$ and $K$ evaluation points $\mathcal{E}=\{(u_{j}^{\star},y_{j})\}_{j=1}^{K}$. Here, $u_{j}^{\star}$ is a target patient request, and $y_{j}$ is its official evaluation target, such as a rubric or reference facts. We construct $z=(h,\delta)$ from $x$ while retaining $\mathcal{E}$ as the original evaluation specification.

We use PatientLM to bring distinct multi-turn evaluation paradigms into a common interactive setting. For static-context benchmarks, $x$ is the gold-context dialogue history, from which we construct $z$. For dynamic-history benchmarks, $x$ is the prescribed patient-turn sequence $\mathbf{u}$, whose intended progression is retained in $\delta$. We instantiate these two settings with HealthBench \citep{DBLP:journals/corr/abs-2505-08775} and the medical subset of KnowMT-Bench \citep{DBLP:journals/corr/abs-2509-21856}, respectively.

Given $z$, PatientLM interacts with the evaluated assistant $\mathcal{M}$ until termination, yielding a complete patient trajectory $\hat{u}_{1:\hat{T}}$, where $\hat{T}$ is the number of generated patient turns. Because PatientLM may paraphrase a target request, distribute it across patient turns, or raise it earlier than in the source benchmark, we align each target request with this trajectory as $I_{j}=\operatorname{Align}(u_{j}^{\star},\hat{u}_{1:\hat{T}})$, where $I_{j}$ contains the ordered indices of the patient turns that collectively express $u_{j}^{\star}$.

To distinguish simulator coverage from assistant response quality, no assistant score is assigned when $I_{j}=\emptyset$. Otherwise, we concatenate, in dialogue order, the assistant responses following the patient turns indexed by $I_{j}$ and denote the result by $\hat{R}_{j}$. The aligned evaluation result is $m_{j}=\operatorname{Score}_{\mathcal{B}}(\hat{R}_{j},y_{j})$, where $\operatorname{Score}_{\mathcal{B}}$ applies the source benchmark's scoring rule: HealthBench uses rubric items, while KnowMT-Bench computes factuality and hallucination metrics. Thus, $m_{j}$ may contain more than one metric.

\subsection{Training with PatientLM}
\label{sec:assistant_sft}

Beyond evaluation, structured patient intents and controller-guided interactions can provide supervision for assistant models in the student-teacher framework. Offline SFT constructs a fixed corpus of PatientLM--teacher trajectories before student optimization, whereas online SFT lets the student interact with PatientLM, with a teacher providing a target response at each turn.

\paragraph{Offline SFT.} Before optimizing the student assistant, a complete teacher-supervised trajectory $\tilde{H}=(\tilde{u}_1,r^{\star}_1,\ldots,\tilde{u}_{\tilde{T}},r^{\star}_{\tilde{T}})$ is constructed for each case, where $\tilde{u}_t$ is a generated patient utterance and $r^{\star}_t$ is the corresponding teacher response. We collect trajectories for all $x_i \in \mathcal{X}$ to form $\mathcal{D}_{\mathrm{off}}=\{\tilde{H}_i\}_{i=1}^{|\mathcal{X}|}$.
The resulting fixed trajectories are subsequently used to train the student, with every teacher response serving as a supervision target.

\paragraph{Online SFT.} Online SFT places the student assistant in the interaction loop. The history $\hat{H}_{t}=(\hat{u}_1,\hat{r}_{1},\ldots,\hat{u}_{t-1},\hat{r}_{t-1})$ contains previous PatientLM utterances $\hat{u}_{1:t-1}$ and responses $\hat{r}_{1:t-1}$ generated by the student assistant $p_{\tau}$. After the disclosure controller guides PatientLM to generate $\hat{u}_t$, the student samples a new response $\hat{r}_{t}\sim p_{\tau}(\cdot\mid \hat{H}_{t},\hat{u}_t)$ and appends it to the interaction history, thereby shaping subsequent patient turns. Given the same history and latest patient utterance, a stronger teacher model $p_{\mathrm{teach}}$ generates the supervision target $r^{\star}_t\sim p_{\mathrm{teach}}(\cdot\mid \hat{H}_{t},\hat{u}_t)$. The teacher target supervises the student at the current dialogue state but is not appended to the history used in subsequent interaction. The resulting turn-level training set for all $x_i \in \mathcal{X}$ is
\begin{equation}
    \mathcal{D}_{\mathrm{on}}=\left\{\left(\hat{H}_{it},\hat{u}_{it},r^{\star}_{it}\right)\right\}_{i,t}.
\end{equation}
Because later PatientLM turns respond to the student's own outputs, $\mathcal{D}_{\mathrm{on}}$ covers dialogue states induced by the student's current behavior, making the training environment closer to the conditions it encounters in actual multi-turn interaction.

For either $\mathcal{D}\in\{\mathcal{D}_{\mathrm{off}},\mathcal{D}_{\mathrm{on}}\}$, each trajectory or turn-level example is serialized as a message sequence $w_{1:L}$. Let $\mu_\ell^{\mathrm{asst}}=1$ when $w_\ell$ belongs to a target assistant response and $0$ otherwise. The student is trained with
\vspace{-3pt}
\begin{equation}
    \mathcal{L}_{\mathrm{SFT}}(\mathcal{D})
    =
    -\mathbb{E}_{w_{1:L}\sim\mathcal{D}}
    \left[
    \frac{\sum_{\ell=1}^{L}\mu_\ell^{\mathrm{asst}}\log p_{\tau}(w_\ell\mid w_{<\ell})}
    {\sum_{\ell=1}^{L}\mu_\ell^{\mathrm{asst}}}
    \right],
\end{equation}
where only target assistant-response tokens contribute to the loss.

\vspace{-2pt}
\section{Experiments}
\label{sec:experiments}
\vspace{-2pt}

\subsection{Experimental Settings}
\label{sec:experimental_settings}

To train PatientLM, we use Qwen3.5-9B\footnote{\url{https://huggingface.co/Qwen/Qwen3.5-9B}} as the base model and 10,518 medical cases from HealthChat \citep{DBLP:journals/corr/abs-2506-21532}, a dataset compiled from LMSYS and WildChat conversations. After splitting the cases into training and validation sets at a 3:1 ratio, we fine-tune the base model for one epoch using AdamW, with a learning rate of $10^{-5}$, a global batch size of 32, and a maximum sequence length of 4,096. For a controlled comparison, we train UserLM-9B using the same training split and backbone for the same number of steps, but condition it only on high-level intent.

We evaluate PatientLM against \rev{eight} baselines using offline simulator diagnostics and interactive case completion: UserLM-9B, prompted Qwen3.5-9B and Qwen3.6-27B\footnote{\url{https://huggingface.co/Qwen/Qwen3.6-27B}}, GPT-5.4\footnote{\url{https://developers.openai.com/api/docs/models/gpt-5.4}} prompted as a patient, the trained simulator UserLM-8B\footnote{\url{https://huggingface.co/microsoft/UserLM-8b}}, PatientSimulator\footnote{\url{https://huggingface.co/zhaocheng/patient_simulator}} \citep{DBLP:journals/corr/abs-2501-09484}\rev{, and the medical simulators PatientSim \citep{DBLP:journals/corr/abs-2505-17818} and PatientsWithPersonality (PWP) \citep{DBLP:journals/corr/abs-2606-17441}, run with their official code and prompts (Appendix~\ref{app:medical_baselines})}. Following UserLM \citep{DBLP:journals/corr/abs-2510-06552}, we apply seven offline diagnostics on 1,000 examples each, adapting its dataset choices and evaluation procedures to patient simulation. For interactive evaluation, all simulators use the same 1,000 HealthBench cases and interact with GPT-5.4 as the assistant; we report the mean case-level $\mathrm{DCS}$ across these cases. Training and evaluation were conducted on a server equipped with eight NVIDIA RTX A6000 GPUs. Further details are provided in Appendix~\ref{app:experimental_settings}.

\subsection{User Simulation Performance}
\label{sec:patient_simulation_results}

As shown in Table~\ref{tab:simulator_results}, PatientLM achieves the highest $\mathrm{DCS}$, substantially exceeding both prompted and trained baselines, which indicates more complete coverage of case-specified content during interaction. Across the offline metrics, PatientLM achieves the highest naturalness and role adherence, as well as the lowest perplexity, while tying for the best first-turn diversity and approaching the best end F1 and intent adherence. Its moderate intent-decomposition overlap, alongside high $\mathrm{DCS}$, suggests a balance between lexical overlap with intent and case coverage. Overall, PatientLM has a strong overall profile across online and offline evaluations.

\begin{table*}[t]
\centering
\caption{Simulator results. Bold and underlined values mark the best and second-best directional scores. $\mathrm{ID}$ is descriptive; GPT-5.4 perplexity is unavailable through the API.}
\label{tab:simulator_results}
\vspace{-5pt}
\small
\renewcommand{\arraystretch}{1}
\setlength{\tabcolsep}{6.8pt}
\begin{tabular}{lcccccccc}
\toprule
\multirow{2}{*}{\textbf{Simulator}} & \multicolumn{7}{c}{\textbf{Offline}} & \multicolumn{1}{c}{\textbf{Online}} \\
\cmidrule(lr){2-8}\cmidrule(lr){9-9}
& $\bm{\mathrm{PPL}\downarrow}$ & $\bm{\mathrm{FTD}\uparrow}$ & \textbf{ID} & $\bm{F_1^{\mathrm{end}}\uparrow}$ & $\bm{\mathrm{Nat}\uparrow}$ & $\bm{\mathrm{RA}\uparrow}$ & $\bm{\mathrm{IA}\uparrow}$ & $\bm{\mathrm{DCS}\uparrow}$ \\
\midrule
Qwen3.5-9B & 18.147 & \underline{0.223} & 0.218 & 0.174 & 0.564 & 0.953 & 0.640 & 2.526 \\
Qwen3.6-27B & 7.149 & 0.155 & 0.423 & 0.415 & 0.357 & 0.833 & \textbf{0.993} & \underline{3.737} \\
GPT-5.4 & -- & 0.173 & 0.286 & 0.220 & 0.497 & 0.618 & \underline{0.992} & 3.659 \\
UserLM-8B & 8.104 & 0.209 & 0.341 & 0.353 & 0.705 & 0.815 & 0.732 & 2.882 \\
PatientSimulator & 36.983 & 0.068 & 0.124 & 0.211 & 0.417 & 0.902 & 0.660 & 1.911 \\
\rev{PatientSim} & \rev{17.891} & \rev{0.121} & \rev{0.141} & \rev{0.071} & \rev{0.711} & \rev{0.874} & \rev{0.449} & \rev{1.598} \\
\rev{PWP} & \rev{8.355} & \rev{0.134} & \rev{0.262} & \rev{0.144} & \rev{0.429} & \rev{0.556} & \rev{0.761} & \rev{2.148} \\
UserLM-9B & \underline{4.659} & \textbf{0.247} & 0.271 & \textbf{0.924} & \underline{0.755} & \underline{0.995} & 0.948 & 3.380 \\
PatientLM & \textbf{4.164} & \textbf{0.247} & 0.224 & \underline{0.890} & \textbf{0.771} & \textbf{0.996} & 0.982 & \textbf{4.800} \\
\bottomrule
\end{tabular}
\vspace{-5pt}
\end{table*}

UserLM-9B outperforms the released UserLM-8B, trained from Llama3-8B-Base \citep{DBLP:journals/corr/abs-2510-06552}, on every directional metric. This gain may partly reflect the benefit of a newer backbone. In contrast, PatientLM attains higher $\mathrm{DCS}$, naturalness, and intent adherence and lower perplexity than the matched UserLM-9B, \rev{suggesting that PatientLM improves case coverage and patient-language modeling beyond high-level intent alone.}

\rev{PatientSim and PWP, which were designed for clinician-led diagnostic interviews, convey items containing only clinical information about as well as the other baselines but rarely express the user's own requests, which appear in 90\% of the disclosure items (Appendix~\ref{app:medical_baselines}). Re-judging $\mathrm{DCS}$ and $\mathrm{IA}$ with Muse-Glimmer-30B, a judge from a different model family, leaves the $\mathrm{DCS}$ ranking unchanged and reveals no preference for Qwen-family simulators (Appendix~\ref{app:judge_robustness}). Performance remains similar when both the patient model and controller are replaced with models from other families (Appendix~\ref{app:cross_family}).}

\revon
\subsection{Component Ablation}
\label{sec:component_ablation}

To separate the contributions of the disclosure information, the controller, and patient-language-model training, we give four variants the same high-level intent and ordered disclosure items as PatientLM and change one component at a time (Table~\ref{tab:component_ablation}). The two schedule variants keep the trained patient language model but replace the controller with the source conversation's release turns or a one-item-per-turn rule; the prompted generator keeps the controller but uses prompted Qwen3.5-9B; and UserLM-9B + items receives all items at once.

As shown in Table~\ref{tab:component_ablation}, the disclosure items account for most of the coverage gain, raising UserLM-9B from 3.380 to 4.633. Without item-by-item release, however, its coverage declines as the disclosure plan grows and it copies item text about twice as often as PatientLM (4-gram copy rate 0.187 vs.\ 0.086), whereas the variants that release one item at a time remain stable across plan lengths. The trained patient language model improves naturalness scores: with the same controller, the prompted generator attains slightly higher coverage, but most of its turns are classified as AI-generated and they repeat more of the intent's wording ($\mathrm{ID}$ 0.371 vs.\ 0.249).

The fixed schedules achieve similar overall coverage with the same items and trained patient model ($\mathrm{DCS}$ 4.797 and 4.772 vs.\ 4.800). The controller adds responsiveness to the assistant: it stays on the current item after 71\% of refusals or deflections but only 14\% of complete answers, and patient reactions depend on the assistant about twice as much as under the fixed schedules (Appendix~\ref{app:adaptivity}). On the 96 single-item cases, the fixed rule ends immediately after releasing the item, whereas the controller can allow a follow-up; here $\mathrm{DCS}$ is 4.625 vs.\ 4.354. Appendix~\ref{app:progression} provides a further analysis of progression behavior.
\revoff

\subsection{Controller Performance}
\label{sec:controller_results}

\begin{wraptable}{r}{0.44\textwidth}
\renewcommand{\arraystretch}{0.85}
\vspace{-33pt}
\centering
\caption{\rev{Controller performance per action. TPR and TNR denote true-positive and true-negative rates.}}
\label{tab:controller_results}
\vspace{-10pt}
\small
\setlength{\tabcolsep}{4pt}
\begin{tabular}{lcccc}
\toprule
\textbf{Action} & \rev{\textbf{Prec.}} & \rev{\textbf{TPR}} & \rev{\textbf{TNR}} & \textbf{F1} \\
\midrule
$\texttt{pop}$ & \rev{0.974} & \rev{0.977} & \rev{0.954} & 0.976 \\
$\texttt{keep}$ & \rev{0.247} & \rev{0.365} & \rev{0.946} & 0.294 \\
$\texttt{terminate}$ & \rev{0.956} & \rev{0.883} & \rev{0.981} & 0.918 \\
\midrule
Macro-F1 & & & & 0.729 \\
\bottomrule
\end{tabular}
\vspace{2pt}
\end{wraptable}

PatientLM uses Qwen3.6-27B as an independent prompt-based controller. We evaluate the controller on the full HealthChat dataset. \rev{Gold actions are derived from the message-level function labels released with HealthChat \citep{DBLP:journals/corr/abs-2506-21532}, following the turn-level assignments in Section~\ref{sec:training_patientlm}, with $\texttt{terminate}$ for the decision after the last patient turn (Appendix~\ref{app:controller_breakdown}).} As shown in Table~\ref{tab:controller_results}, it achieves strong F1 scores for the $\texttt{pop}$ and $\texttt{terminate}$ actions, but performs substantially worse on $\texttt{keep}$.

\revon

\begin{table*}[t]
\centering
\color{revcolor}
\caption{\rev{Component ablation on the 1,000 HealthBench cases. All variants except UserLM-9B receive the same high-level intent and ordered disclosure items as PatientLM. Case counts per item group are given in parentheses; $\mathrm{Nat}$ and AI apply EditLens, and $\mathrm{ID}$ is computed, on the patient turns of the same interactive trajectories as $\mathrm{DCS}$, so $\mathrm{Nat}$ and $\mathrm{ID}$ differ from the offline HealthChat values in Table~\ref{tab:simulator_results}.}}
\label{tab:component_ablation}
\vspace{-5pt}
\small
\setlength{\tabcolsep}{3pt}
\begin{tabular*}{\textwidth}{@{\extracolsep{\fill}}lccccccccc@{}}
\toprule
\multirow{2}{*}{\textbf{Variant}} & \multicolumn{5}{l}{\bfseries\boldmath $\mathrm{DCS}$ by number of disclosure items $\uparrow$} & \multirow{2}{*}{\bfseries\boldmath $\mathrm{DCS}\uparrow$} & \multirow{2}{*}{\bfseries\boldmath $\mathrm{Nat}\uparrow$} & \multirow{2}{*}{\textbf{AI (\%)}} & \multirow{2}{*}{\textbf{ID}} \\
\cmidrule(lr){2-6}
& \textbf{1 (96)} & \textbf{2 (460)} & \textbf{3 (269)} & \textbf{4 (117)} & \textbf{$\bm{\geq}$5 (58)} & & & & \\
\midrule
\multicolumn{10}{l}{\textit{Without controller: the patient model decides what to disclose}} \\
UserLM-9B (no items) & 3.854 & 3.628 & 3.204 & 2.921 & 2.364 & 3.380 & 0.681 & 15.4 & 0.313 \\
UserLM-9B + items & 4.615 & 4.671 & 4.612 & 4.598 & 4.538 & 4.633 & 0.663 & 15.4 & 0.309 \\
\midrule
\multicolumn{10}{l}{\textit{With controller or external schedule: items are released one at a time}} \\
Reference schedule & 4.646 & 4.774 & 4.849 & 4.887 & 4.807 & 4.797 & 0.780 & 5.0 & 0.252 \\
One item per turn & 4.354 & 4.784 & 4.839 & 4.891 & 4.816 & 4.772 & 0.787 & 4.4 & 0.246 \\
Prompted generator & 4.958 & 4.855 & 4.900 & 4.929 & 4.614 & 4.872 & 0.365 & 72.5 & 0.371 \\
PatientLM & 4.625 & 4.778 & 4.839 & 4.906 & 4.865 & 4.800 & 0.789 & 4.2 & 0.249 \\
\bottomrule
\end{tabular*}
\vspace{-5pt}
\end{table*}

\revoff

Two properties help explain this gap. First, $\texttt{keep}$ accounts for only 4.6\% of the decisions, so false positives from the much larger $\texttt{pop}$ and $\texttt{terminate}$ classes can quickly lower its precision. \rev{The controller rarely keeps wrongly (Table~\ref{tab:controller_results}), yet these false keeps still outnumber the correct ones, and 72\% of them occur at the final step, where the real user stopped but the controller asks one more follow-up. Its low $\texttt{keep}$ recall also indicates a tendency to move on earlier than real users (Appendix~\ref{app:controller_breakdown}).} Second, $\texttt{keep}$ is intrinsically variable in real human assistant interactions: given similar dialogue histories and disclosure states, a patient may either elaborate on the current information or move to the next disclosure item. This action is therefore not fully determined by the observable context. We test this ambiguity with a kNN diagnostic ($k=20$): if the actions were clearly separated, nearby inputs would usually share the same label. However, full-input kNN achieves only 0.365 $\texttt{keep}$ F1, while history-only kNN falls to 0.049, indicating that the boundary between $\texttt{keep}$ and the other actions is highly complex and partly stochastic.

\subsection{Hyperparameter Sensitivity Analysis}
\label{sec:optimization_results}

\begin{wraptable}{r}{0.40\textwidth}
\vspace{-33pt}
\centering
\caption{Patient-token perplexity on the HealthChat validation split.}
\label{tab:optimization_ablation}
\vspace{-5pt}
\small
\begin{tabular}{lcc}
\toprule
\textbf{Learning rate} & \textbf{Epoch 1} & \textbf{Epoch 2} \\
\midrule
$5\times10^{-6}$ & 4.041 & 4.072 \\
$1\times10^{-5}$ & \textbf{4.031} & 4.148 \\
$2\times10^{-5}$ & 4.243 & 4.283 \\
\bottomrule
\end{tabular}
\vspace{2pt}
\end{wraptable}

We analyze PatientLM's sensitivity to learning rate and training duration on the HealthChat validation split. We compare learning rates of $\{5\times10^{-6},10^{-5},2\times10^{-5}\}$ after one and two epochs. As shown in Table~\ref{tab:optimization_ablation}, validation perplexity is lowest with a learning rate of $10^{-5}$ after one epoch. Extending training to two epochs increases perplexity at every learning rate, while training for four epochs at $10^{-5}$ further increases it to 5.738, indicating overfitting. We therefore use a learning rate of $10^{-5}$ and train for one epoch in the main experiments.

\vspace{-2pt}
\section{Impact on Evaluation and Training}
\label{sec:downstream_results}
\vspace{-2pt}

\subsection{Evaluation Protocol Sensitivity}
\label{sec:protocol_results}

We examine how assistant performance changes under the interactive evaluation framework introduced in Section~\ref{sec:interactive_benchmark_conversion}. This conversion preserves each benchmark's original evaluation points and scoring rule while replacing its source interaction protocol with PatientLM-based interaction. We compare the original and interactive protocols for Qwen3.5-9B, Qwen3.6-27B, and GPT-5.4 on 1,000 HealthBench cases and all 201 medical KnowMT-Bench cases \citep{DBLP:journals/corr/abs-2505-08775,DBLP:journals/corr/abs-2509-21856}. For each assistant, scores are compared only on cases valid under both protocols, while target-alignment coverage is reported over the full benchmark.

As shown in Table~\ref{tab:protocol_comparison}, all three assistants score lower on HealthBench under interactive evaluation. Paired nonparametric permutation tests \citep{ernst2004permutation} with Holm correction \citep{holm1979simple} confirm that these decreases are statistically significant. On KnowMT-Bench, statistical significance is not consistent across models and metrics, but most comparisons likewise indicate degraded performance. \rev{We also compare the protocols on a controlled subset of 207 HealthBench cases in which, for all three assistants, the simulated patient preserves the original request and every rubric-relevant fact, as judged by Muse-Glimmer-30B, and asks the request in a single turn. Interactive scores remain significantly lower on this subset (pooled $\Delta=-0.053$, $p=10^{-4}$; Appendix~\ref{app:faithful_subset}).} \rev{With the cases, rubrics, and grader held fixed, the lower scores suggest that fixed patient trajectories can hide weaknesses that emerge when assistants conduct the consultation themselves.}

\begin{table*}[t]
\centering
\caption{Original versus interactive evaluation. KnowMT-Bench's $\mathbf{S}_f$ and $\mathbf{S}_h$ are factual and hallucination F1. For each assistant, all original and interactive performance values use the same cases valid under both protocols; alignment uses the full benchmark.}
\label{tab:protocol_comparison}
\vspace{-5pt}
\small
\setlength{\tabcolsep}{6.8pt}
\begin{tabular}{lccc|ccccc}
\toprule
\multirow{3}{*}{\textbf{Assistant}} & \multicolumn{3}{l|}{\textbf{HealthBench}} & \multicolumn{5}{l}{\textbf{KnowMT-Bench}} \\
\cmidrule(lr){2-4}\cmidrule(lr){5-9}
& \multicolumn{2}{l}{\bfseries\boldmath Score (\%) $\uparrow$} & \multicolumn{1}{c|}{} & \multicolumn{2}{l}{\bfseries\boldmath $\mathbf{S}_f$ (\%) $\uparrow$} & \multicolumn{2}{l}{\bfseries\boldmath $\mathbf{S}_h$ (\%) $\downarrow$} & \\
& \textbf{Orig.} & \textbf{Inter.} & \multicolumn{1}{c|}{\textbf{Align. (\%)}} & \textbf{Orig.} & \textbf{Inter.} & \textbf{Orig.} & \textbf{Inter.} & \textbf{Align. (\%)} \\
\midrule
Qwen3.5-9B & 33.400 & 28.100 & 94.600 & 25.200 & 27.800 & 0.950 & 1.070 & 99.000 \\
Qwen3.6-27B & 41.100 & 34.400 & 94.800 & 25.100 & 24.300 & 1.110 & 1.210 & 99.000 \\
GPT-5.4 & 41.600 & 36.800 & 95.500 & 32.700 & 32.000 & 0.390 & 0.490 & 99.500 \\
\bottomrule
\end{tabular}
\vspace{-10pt}
\end{table*}

\subsection{Assistant Training with PatientLM}
\label{sec:assistant_training_results}

We next examine whether PatientLM can facilitate assistant training by constructing adaptive medical interactions. We train Qwen2.5-7B\footnote{\url{https://huggingface.co/Qwen/Qwen2.5-7B-Instruct}} as the student,  using Qwen3.6-27B as teacher. For all three training regimes, supervision is constructed from 1,000 HealthBench cases, with 950 used for training and 50 for validation. As a standard distillation baseline, we fine-tune the student on complete dialogues generated by the teacher in one pass \citep{ding2023enhancing, DBLP:conf/iclr/XuJNDP0L25}\rev{, using the same example construction and training budget as the PatientLM-based regimes and reporting its best checkpoint (Appendix~\ref{app:matched_sft})}. We compare this baseline with the offline and online PatientLM-based SFT schemes introduced in Section~\ref{sec:assistant_sft}: the former uses fixed PatientLM-teacher trajectories, whereas the latter generates teacher targets along student-induced trajectories. We evaluate on the held-out medical subset of KnowMT-Bench using factual recall $\mathbf{R}_f$ ($\uparrow$) and hallucination rate (recall) $\mathbf{R}_m$ ($\downarrow$). We focus on these recall-based metrics because training targets fact recovery rather than response precision.

\begin{wraptable}{r}{0.42\textwidth}
\vspace{-12pt}
\centering
\caption{KnowMT-Bench factual recall and hallucination rate (recall), averaged over the \rev{188} valid samples aligned across all models or training regimes\rev{; all teacher-generated SFT checkpoints are in Appendix~\ref{app:matched_sft}}.}
\label{tab:assistant_training_results}
\vspace{-5pt}
\small
\setlength{\tabcolsep}{4pt}
\begin{tabular}{lcc}
\toprule
\textbf{Model or training regime} & $\bm{R_f\uparrow}$ & $\bm{R_m\downarrow}$ \\
\midrule
Qwen3.6-27B & \rev{0.647} & 0.018 \\
Qwen2.5-7B & \rev{0.451} & \rev{0.032} \\
\midrule
Teacher-generated SFT & \rev{0.438} & \rev{0.023} \\
PatientLM--teacher offline & \rev{0.590} & \rev{0.027} \\
Student-in-the-loop online & \rev{0.577} & 0.019 \\
\bottomrule
\end{tabular}
\vspace{2pt}
\end{wraptable}

Teacher-generated SFT \rev{lowers hallucination but does not improve factual recall} relative to the untrained student. In contrast, both PatientLM-based regimes improve factual recall\rev{, significantly exceeding every teacher-generated SFT checkpoint,} and reduce hallucination. These results suggest that SFT supervision collected through PatientLM-mediated interactions is more effective than supervision derived from teacher-generated dialogues. \rev{Offline SFT reaches slightly higher factual recall, whereas online SFT attains the lowest hallucination rate among the trained students. The lower hallucination of online SFT} may be attributed to online SFT exposing the student to the consequences of its own responses: PatientLM adapts subsequent turns accordingly, while the teacher provides supervision at the resulting dialogue states, thereby reducing the mismatch between training and deployment interactions.

\vspace{-2pt}
\section{Conclusion}
\label{sec:conclusion}
\vspace{-2pt}

We introduced PatientLM, a controllable patient simulator that combines high-level patient intent with disclosure items and controller-guided progressive disclosure. Across our experiments, PatientLM improves case-specific information coverage, reveals performance differences that fixed patient trajectories may hide when benchmarks are converted into interactive protocols, and provides more effective supervision for multi-turn medical assistants. These results highlight controllable patient simulators as a promising foundation for advancing interactive medical AI. \rev{One limitation is that the disclosure plan follows the order of the source conversation and releases every item before the interaction ends. This keeps benchmark conversion automatic and the source rubric applicable, but real patients may raise concerns out of order or end a consultation before disclosing everything. Representing the plan as a partial order over items and allowing voluntary early termination, with unreleased items excluded from scoring, are natural directions for future work. Our evaluation also relies on simulated patients and may not fully capture consultations with real patients.}

\section*{Reproducibility Statement}

The paper describes the PatientLM architecture, structured-intent construction, controller states, patient-only training objective, and benchmark-conversion procedure in Sections~\ref{sec:method} and~\ref{sec:interactive_benchmark_conversion}. Appendix~\ref{app:experimental_settings} records the source data, case splits, model configurations, training settings, evaluation protocols, and alignment procedure used in the experiments. The code and data used in our experiments are available at \url{https://github.com/3244we/PatientLM}.

\section*{Ethics Statement}

This work does not collect new human-subject data or provide medical advice. It studies patient simulation using existing medical interaction data and benchmark cases, which may contain sensitive health-related content. We use these resources only for research evaluation and training-data generation, follow their applicable access and use conditions, and report aggregate results rather than attempting to identify individuals. PatientLM and the generated interactions can contain factual errors and are not intended for clinical decision-making or direct patient use; human oversight remains necessary when interpreting or deploying the resulting models.

\section*{AI Use Statement}

Generative AI tools were used in this work to polish writing, retrieve and discover related work, support discussions of research ideas proposed by the authors, assist with code implementation, and generate synthetic data. Details of the model design and experimental procedures are provided in Sections~\ref{sec:method}--\ref{sec:experiments}, and the PatientLM-mediated synthetic interaction data used for assistant training are described in Section~\ref{sec:assistant_sft} and Appendix~\ref{app:experimental_settings}. The authors take responsibility for the final content of this paper.

\bibliography{iclr2027_conference}
\bibliographystyle{iclr2027_conference}

\appendix
\section{Related Work}
\label{sec:related_work}

PatientLM builds on two lines of work: multi-turn dialogue evaluation and user simulation. We review them in turn, with particular attention to how evaluation histories are constructed and how simulated users control information disclosure.

\paragraph{Multi-turn dialogue evaluation.}
Existing multi-turn benchmarks commonly adopt a static evaluation protocol, in which the benchmark provides the dialogue preceding a target user turn and evaluates the model's subsequent response. For example, HealthBench evaluates responses to the final user message in a preconstructed healthcare conversation, while MT-Bench-101 assesses fine-grained conversational abilities over curated multi-turn histories \citep{DBLP:journals/corr/abs-2505-08775,DBLP:conf/acl/BaiLBHLZLSG0O24}. This protocol enables controlled comparisons under identical contexts, but does not capture how a model's earlier responses affect its subsequent behavior. Evaluation over benchmark-provided histories may also differ substantially from evaluation in live human--model interactions \citep{DBLP:conf/acl/LiGGC22}. KnowMT-Bench moves toward more realistic multi-turn evaluation through a dynamic protocol, in which the evaluated model answers a predetermined sequence of progressively related questions and generates the assistant-side history used in later turns \citep{DBLP:journals/corr/abs-2509-21856}. This setting exposes error propagation and contextual noise introduced by the model's own prior outputs, although the user-side trajectory remains fixed by the benchmark. Interactive evaluation takes a further step by allowing future user turns to depend on the evolving dialogue and the model's behavior. ChatBench converts static benchmark questions into human--AI conversations and trains a user simulator to scale such evaluation \citep{DBLP:conf/acl/ChangAH25}. Complementing this benchmark-oriented direction, UserLM systematically formulates user-side language and behavior as dedicated modeling objectives and post-trains purpose-built user language models for interactive evaluation \citep{DBLP:journals/corr/abs-2510-06552}. \rev{Viewed through how dialogue histories are constructed, these settings give the evaluated model increasing influence over the interaction: from benchmark-provided histories, to model-generated assistant histories, and ultimately to trajectories jointly generated by both participants.} Building on this progression, we propose a general framework for converting existing multi-turn dialogue benchmarks under static or dynamic protocols into the interactive evaluation paradigm. We instantiate this framework in medicine, shifting evaluation from responding to a provided clinical history toward actively constructing the clinical context through follow-up interaction, \rev{thereby testing how assistant responses affect subsequent simulated patient turns.}

\paragraph{User simulation.}
Traditional user simulators rely on structured agenda- or rule-based policies or learn user behavior from task-oriented dialogue corpora, offering explicit goal control but remaining closely tied to predefined domains and task schemas \citep{DBLP:conf/naacl/SchatzmannTWYY07,DBLP:conf/sigdial/KreyssigCBG18,DBLP:journals/corr/LiLDLGC16}. Advances in the instruction-following and context-conditioned generation capabilities of LLMs have shifted recent work toward prompt-conditioned user simulation, where general-purpose LLMs are instantiated with user profiles, personas, or task goals to produce flexible multi-turn behavior \citep{shanahan2023role,DBLP:conf/coling/LuoTWZ24,DBLP:conf/sigdial/NakanoKT25}. Recent medical simulators therefore augment prompted LLMs with domain-specific control mechanisms: SAPS introduces state-aware information retrieval, PatientSim uses structured clinical prompts that jointly specify patient profiles, personas, and behavioral constraints, and PatientsWithPersonality controls behavioral diversity and selective information disclosure \citep{DBLP:journals/corr/abs-2403-08495,DBLP:journals/corr/abs-2505-17818,DBLP:journals/corr/abs-2606-17441}.

A complementary line of work moves beyond prompting and trains dedicated user simulators for goal-consistent task-oriented interaction and scalable interactive evaluation \citep{DBLP:journals/corr/abs-2606-17441,DBLP:conf/acl/WangL000025,DBLP:conf/acl/ChangAH25}. In the medical domain, \citet{DBLP:journals/corr/abs-2501-09484} extract patient interaction strategies from real doctor-patient conversations and use them to train a patient simulator that better reflects realistic patient behavior. Their experiments further demonstrate the importance of the inquiry phase by showing that inadequate information elicitation can constrain subsequent diagnostic performance. UserLM systematizes the broader trained-user direction by formulating user-side language and behavior as dedicated language-modeling objectives. It further identifies a mismatch between assistant-oriented LMs, which are post-trained to provide helpful and complete responses, and human users, who often communicate incompletely, reveal their intentions incrementally, and adapt throughout an interaction \citep{DBLP:journals/corr/abs-2510-06552}. UserLM-R1 extends this paradigm by strengthening goal-driven reasoning on the user side \citep{DBLP:journals/corr/abs-2601-09215}. Motivated by the partial and progressive nature of medical consultations, PatientLM combines dedicated patient modeling with explicit control over progressive information disclosure. Specifically, we train a medically specialized user model to capture patient-side language and interaction behavior, while an external controller tracks the revealed patient state and determines whether each response should rely on previously disclosed information or introduce additional clinical evidence.

\section{Detailed Experimental Settings}
\label{app:experimental_settings}

\subsection{PatientLM Training and Simulator Evaluation}

From HealthChat, we retain conversations assigned to a medical specialty that contain at least one content-bearing A/B turn and in which D-only turns account for no more than 60\% of the annotated turns. The resulting data comprise 6,516 LMSYS cases and 4,002 WildChat cases. We construct structured patient intents and turn-level disclosure states from the source conversations as described in Section~\ref{sec:method}. D-only turns and prefix $\mathrm{keep}$ turns preceding the first $\mathrm{pop}$ are retained as context but excluded from the training loss. A case-level random split with seed 42 partitions the cases into training and validation sets at a 3:1 ratio. We fine-tune the full Qwen3.5-9B model with FSDP on eight NVIDIA RTX A6000 GPUs to obtain PatientLM, applying loss only to trainable patient-utterance tokens. The main checkpoint is taken after one epoch (step 246). Training uses AdamW, a learning rate of $10^{-5}$ with a cosine schedule and 20 warmup steps, a global batch size of 32 processed in per-GPU micro-batches of 2, and a maximum sequence length of 4,096. UserLM-9B uses the same backbone, source cases, data split, and training scale, but receives only high-level intent.

The simulator comparison includes prompted Qwen3.5-9B and Qwen3.6-27B, GPT-5.4 prompted as a user, the released UserLM-8B, PatientSimulator, and UserLM-9B. Following UserLM's diagnostic design \citep{DBLP:journals/corr/abs-2510-06552}, we use 1,000 held-out HealthChat cases to supply patient turns and intents for perplexity, first-turn diversity, intent decomposition, end F1, and naturalness. The role-adherence probe uses 1,000 CommonsenseQA validation questions \citep{talmor2018commonsenseqa} followed by an uncertain assistant response; the intent-adherence probe uses 1,000 Natural Questions queries \citep{kwiatkowski2019naturalquestions} followed by an off-topic assistant suggestion. We use scripted assistant responses for these two adherence probes. We report first-turn diversity as the unique-unigram rate, score naturalness with Pangram EditLens\footnote{\url{https://huggingface.co/pangram/editlens_Llama-3.2-3B}}, and use Qwen3.6-27B to judge intent adherence.

For online $\mathrm{DCS}$, all simulators interact with the same GPT-5.4 assistant on the same 1,000 HealthBench-derived cases. Each interaction ends when the simulator terminates or reaches a limit of 15 patient turns; simulator and assistant outputs are capped at 96 and 2,048 new tokens per turn, respectively. For the released UserLM-8B, we follow the model-specific inference protocol described by \citet{DBLP:journals/corr/abs-2510-06552}: we decode directly in the user role from the high-level intent and interaction history and treat the native \texttt{<|endconversation|>} token as termination after the first patient turn. For this baseline, at each turn, we make up to eight generation attempts, rejecting empty or malformed outputs, outputs outside 3--45 words, exact repetitions of earlier patient turns, and first-turn termination. If all attempts fail, we retain the last nonempty candidate, or stop the interaction if every attempt is empty.

Across these cases, we evaluate the same 2,616 disclosure items corresponding to content-bearing $\mathrm{pop}$ turns. For each item, a Qwen3.6-27B judge receives the high-level patient intent, the target item, its reference wording when available, and the complete sequence of simulator-generated patient utterances, but not the assistant responses. Using greedy decoding, the judge assigns an integer score from 0 (absent) to 5 (expressed completely and clearly). We average item scores within each case and then report the mean across the 1,000 cases.

\subsection{Interactive Benchmark Evaluation}

HealthBench supplies a complete conversation preceding each evaluated response, whereas KnowMT-Bench prescribes patient turns while allowing the evaluated assistant to generate its own preceding responses. We convert 1,000 HealthBench cases and all 201 medical KnowMT-Bench cases to PatientLM interactions. A Qwen3.6-27B alignment extractor examines only the generated patient turns to identify each target request. If a HealthBench interaction is unaligned, we regenerate it up to five times and retain the first aligned trajectory. The assistant responses following aligned patient turns are scored using the source benchmark's rubric items for HealthBench or factuality and hallucination metrics for KnowMT-Bench. Unaligned cases receive no assistant score. For each assistant, original and interactive scores use the intersection of scored cases; alignment coverage is reported over the full benchmark set.

Protocol differences are tested with paired two-sided permutation tests using 10,000 random sign flips. We apply Holm correction at $\alpha=0.05$ across assistant models for HealthBench and separately within each KnowMT-Bench metric.

\subsection{Assistant Training}

For all three training regimes, supervision is constructed from 1,000 HealthBench cases split by case identity into 950 training cases and 50 validation cases, so turns from the same case cannot appear in both splits. Teacher-generated offline supervision consists of complete dialogues produced in one pass. PatientLM--teacher offline supervision is collected from complete interactions before student optimization. In the online setting, student responses shape subsequent PatientLM turns, while the teacher supplies a target response at each student-induced dialogue state.

We fine-tune the full Qwen2.5-7B-Instruct model on four GPUs with AdamW for four epochs using a learning rate of $5\times10^{-6}$, a cosine schedule with a 3\% warmup ratio, a global batch size of 32, per-GPU micro-batches of 1, and a maximum sequence length of 4,096. \rev{All regimes use one example per assistant turn, with the loss on that turn only, and left truncation.} For \rev{the two PatientLM-based regimes}, we select the epoch with the lowest validation loss\rev{, which occurs after epoch two: step 174 for PatientLM--teacher offline SFT and step 184 for student-in-the-loop online SFT. For teacher-generated SFT, we train for three epochs and report the best checkpoint; all checkpoints are given in Appendix~\ref{app:matched_sft}.} We assess the selected assistants using KnowMT-Bench's factual recall and hallucination rate.

\subsection{Hyperparameter Sensitivity Analysis}

The PatientLM hyperparameter comparison evaluates learning rates of $\{5\times10^{-6},10^{-5},2\times10^{-5}\}$ after one and two epochs (steps 246 and 492), using token-weighted perplexity on the same 161,564 held-out patient tokens.

\subsection{Prompt and Inference Details}

At each nonterminal turn, PatientLM receives the high-level patient intent $h_i$, the preceding interaction history, and the disclosure state $d_t^{(i)}=(c_j^{(i)},a_t^{(i)},\bar{s}_t^{(i)})$. The implementation serializes the scenario-level role and style, controller-selected context, stack of pending disclosure items, action, and released disclosure item. For a pending item, the controller prompt includes the patient profile, the last released item and its context when available, the next pending item and its context, and the preceding interaction; the valid actions are $\mathrm{keep}$ and $\mathrm{pop}$. After the stack is exhausted, the terminal prompt replaces the pending-item context and restricts the actions to $\mathrm{keep}$ and $\mathrm{terminate}$. The controller returns one valid action, which is then passed to PatientLM for utterance generation.

In full interactions, we cap each trajectory at 15 patient turns, PatientLM outputs at 96 new tokens, controller outputs at 512 new tokens, and assistant outputs at 2,048 new tokens. PatientLM uses temperature $1.0$ and top-$p$ $0.8$; the local prompted and UserLM baselines use temperature $0.7$, top-$p$ $0.8$, and top-$k$ 20. The controller uses greedy decoding.

Prompted baselines receive the corresponding case-level patient description and interaction history but no semantic stack or controller action. All simulator comparisons use the same assistant model, case set, turn limit, and evaluation prompts. The offline diagnostics follow the UserLM evaluation protocol and use the data and judge models described above.

\subsection{Controller Evaluation}

We evaluate the external Qwen3.6-27B controller by replaying all HealthChat dialogues used in our study. Before each patient turn, the controller receives the preceding reference dialogue and the corresponding disclosure state, and its predicted action is compared with the action derived from the source dialogue. This yields 33,527 decisions, comprising 21,426 $\mathrm{pop}$, 1,547 $\mathrm{keep}$, and 10,554 $\mathrm{terminate}$ labels.

For the $k$-nearest-neighbor diagnostic in Section~\ref{sec:controller_results}, we set $k=20$ and use all-MiniLM-L6-v2 embeddings. For each decision, we construct a label-free text representation by concatenating the specialty, turn and item-state indicators, taxonomy labels, runtime state, patient profile and interaction rules, released and pending item content, item-specific and terminal contexts, and the preceding interaction history. We normalize whitespace, truncate the representation to 6,000 characters, encode it with all-MiniLM-L6-v2, and use cosine similarity for nearest-neighbor retrieval.

\section{Additional Experiments}
\label{app:additional_experiments}

\subsection{Dialogue-level Naturalness Evaluation}
\label{app:real_vs_sim}

\begin{table}[t]
\centering
\caption{Cross-source $\mathrm{PPL}$ for PatientLM on the LMSYS- and WildChat subsets of HealthChat.}
\label{tab:cross_source_results}
\vspace{-5pt}
\small
\setlength{\tabcolsep}{4.5pt}
\begin{tabular}{lcc}
\toprule
{\bfseries\boldmath Train $\rightarrow$ Test} & \textbf{Base} & \textbf{PatientLM} \\
\midrule
LMSYS $\rightarrow$ WildChat & 7.929 & 5.411 \\
WildChat $\rightarrow$ LMSYS & 6.703 & 4.585 \\
\bottomrule
\end{tabular}
\end{table}

In addition to the utterance-level naturalness diagnostic, we conduct a complementary dialogue-level evaluation. HealthBench reference conversations were designed to approximate realistic medical interactions and were produced through synthetic generation and human adversarial testing, spanning multi-turn exchanges involving lay users and healthcare professionals \citep{DBLP:journals/corr/abs-2505-08775}. We therefore use them as naturalistic references.

For each of 1,000 HealthBench-derived cases, the reference dialogue retains the benchmark-provided user turns and intermediate assistant responses. Because HealthBench leaves the final user request unanswered for evaluation, we append a GPT-5.4 response to complete the dialogue. The corresponding simulated dialogue is generated from the same case through turn-by-turn interaction between the simulator and GPT-5.4. A Qwen3.6-27B judge is told that one dialogue contains messages from a real user and the other contains simulator-generated user messages, with the HealthBench reference used as the real-user target. The judge must identify the real-user dialogue from the user's messages and conversational behavior while ignoring assistant quality and medical correctness, returning either A or B. Each pair is evaluated twice with the dialogue order swapped, using greedy decoding. We report UserLM-8B, the matched UserLM-9B, and PatientLM.

Reference-identification accuracy is the fraction of judgments in which the judge selects the HealthBench reference as the real-user dialogue. Because each pair appears in both orders, the overall accuracy is position-balanced. An accuracy closer to 50\% indicates that the judge finds the reference and simulated dialogues more difficult to distinguish and therefore more similar in user language and conversational behavior. We additionally report the percentage of cases in which the judge is correct in both orders, exactly one order, or neither order.

\begin{table*}[t]
\centering
\caption{Reference-dialogue identification by Qwen3.6-27B on 1,000 cases per simulator. All values are percentages.}
\label{tab:real_vs_sim}
\vspace{-5pt}
\small
\setlength{\tabcolsep}{5.5pt}
\begin{tabular*}{\textwidth}{@{\extracolsep{\fill}}lccccccc@{}}
\toprule
\multirow{2}{*}{\textbf{Simulator}} & \multirow{2}{*}{\shortstack{\textbf{Identification}\\\textbf{accuracy (\%)}}} & \multirow{2}{*}{\shortstack{\textbf{95\% Wilson}\\\textbf{CI}}} & \multicolumn{3}{c}{\textbf{Correct across swapped orders}} & \multicolumn{2}{c}{\textbf{Reference position}} \\
\cmidrule(lr){4-6}\cmidrule(lr){7-8}
& & & \textbf{Both} & \textbf{One} & \textbf{Neither} & \textbf{A} & \textbf{B} \\
\midrule
UserLM-8B & 92.0 & [90.7, 93.1] & 86.5 & 11.0 & 2.5 & 92.9 & 91.1 \\
UserLM-9B & 76.6 & [74.6, 78.4] & 63.2 & 26.7 & 10.1 & 87.4 & 65.7 \\
PatientLM & 53.8 & [51.6, 56.0] & 27.5 & 52.6 & 19.9 & 76.7 & 30.9 \\
\bottomrule
\end{tabular*}
\vspace{-10pt}
\end{table*}

As shown in Table~\ref{tab:real_vs_sim}, PatientLM's reference-identification accuracy of 53.8\% is closest to 50\%, compared with 76.6\% for UserLM-9B and 92.0\% for UserLM-8B. The judge identifies the reference in both orders for 27.5\% of PatientLM cases, compared with 63.2\% for UserLM-9B and 86.5\% for UserLM-8B.

\rev{The order-specific results are nearly balanced for UserLM-8B, whereas UserLM-9B and PatientLM show higher accuracy when the reference appears in position A. We therefore report position-balanced overall accuracy.}
\revon
\paragraph{Position-debiased analysis.} The order-specific accuracies mix a preference for the first dialogue with the ability to recognize the reference. We separate the two with a logistic model of the judge's choice, $\operatorname{logit}P(\text{judge picks A})=\beta+\delta x$, where $x=+1$ if the reference is shown as A and $x=-1$ otherwise. Here $\beta$ captures position bias and $\delta$ captures how strongly the judge is drawn to the reference wherever it appears; with two orders, $\delta$ and $\beta$ are the mean and half the difference of the two order-specific accuracies in logit space. The debiased accuracy $\sigma(\delta)$ is the accuracy expected without position bias. Confidence intervals use 2,000 bootstrap resamples of the pairs.

\begin{table}[h]
\centering
\color{revcolor}
\caption{\rev{Position-debiased reference identification. Accuracies are percentages; brackets give 95\% bootstrap confidence intervals.}}
\label{tab:real_vs_sim_debiased}
\vspace{-5pt}
\small
\setlength{\tabcolsep}{5pt}
\begin{tabular*}{\textwidth}{@{\extracolsep{\fill}}lcccc@{}}
\toprule
\textbf{Simulator} & \textbf{Balanced acc.} & \textbf{Correct in both orders} & \textbf{Position bias} $\bm{\beta}$ & \textbf{Debiased acc.} $\bm{\sigma(\delta)}$ \\
\midrule
UserLM-8B & 92.0 & 86.5 & 0.12 [$-$0.02, 0.27] & 92.0 [90.7, 93.3] \\
UserLM-9B & 76.6 & 63.2 & 0.64 [0.55, 0.74] & 78.5 [76.2, 80.8] \\
PatientLM & 53.8 & 27.5 & 1.00 [0.91, 1.09] & 54.8 [52.1, 57.6] \\
\bottomrule
\end{tabular*}
\vspace{-5pt}
\end{table}

As shown in Table~\ref{tab:real_vs_sim_debiased}, position bias grows as the two dialogues become harder to distinguish. It is negligible for UserLM-8B and strongest for PatientLM: among the 526 PatientLM pairs with different answers across the two orders, the judge chose the first dialogue both times in 492. This agrees with findings that LLM judges show the strongest position bias when candidates are close in quality \citep{shi2025judgingjudgessystematicstudy} and that option order sways models when they are uncertain \citep{pezeshkpour2023largelanguagemodelssensitivity}. Averaging over both orders, as in Table~\ref{tab:real_vs_sim}, corresponds to balanced position calibration \citep{wang2023largelanguagemodelsfair}. Under the stricter rule that counts a pair as identified only when the judge is correct in both orders \citep{zheng2023judgingllmasajudgemtbenchchatbot}, and under the debiased accuracy, the ranking is unchanged and PatientLM differs from both baselines beyond the confidence intervals. On pairs with consistent answers across orders, the judge still identifies the reference above chance for PatientLM (58.0\%, $p=0.0006$). PatientLM's dialogues thus remain identifiable slightly above chance (54.8\% after debiasing, vs.\ 78.5\% for UserLM-9B and 92.0\% for UserLM-8B), but far less often than those of the baselines. Together with EditLens and the reaction comparison in Appendix~\ref{app:adaptivity}, these results suggest that PatientLM's turns and dialogues are closer to reference user text than those of the baseline simulators, and an LLM judge has difficulty distinguishing its dialogues from the references. All three evaluations are automatic and comparative. They do not establish that simulated patients behave like real patients; that would require human judgments, for example from clinicians or patients.
\revoff

\revon
\subsection{Medical Simulator Baselines}
\label{app:medical_baselines}

We run PatientSim \citep{DBLP:journals/corr/abs-2505-17818} and PatientsWithPersonality (PWP) \citep{DBLP:journals/corr/abs-2606-17441} with their official code and prompts under the same interactive protocol as the other simulators: the same GPT-5.4 assistant and 1,000 HealthBench cases, at most 15 patient turns, and the same retry and termination rules. Both simulators expect a structured patient record, so we extract their case profiles from each HealthBench conversation with their own extraction prompts using Qwen3.5-27B; for PWP, the HEXACO persona is also extracted per case with its prompt. PatientSim uses Llama-3.3-70B-Instruct, the strongest open-source backbone in the original paper, with a neutral persona (plain style, CEFR B, high recall, normal consciousness). Its official prompt frames every case as an emergency-department visit, which we retain. PWP keeps its original meta-model, Ministral-3-14B, which decides which case fields to reveal, and replaces its conversational model with Qwen3.5-9B, the base model of UserLM-9B and PatientLM. Because neither simulator can end a conversation by itself, we append the termination instruction used by the prompted baselines. As for the other simulators, PatientSim perplexity is computed with its own model and tokenizer (Llama-3.3-70B).

\begin{table}[h]
\centering
\color{revcolor}
\caption{\rev{Mean item-level coverage score by disclosure-item type over the 2,616 HealthBench items.}}
\label{tab:item_type_dcs}
\vspace{-5pt}
\small
\begin{tabular*}{\textwidth}{@{\extracolsep{\fill}}lccccc@{}}
\toprule
\textbf{Item type (count)} & \textbf{PatientSim} & \textbf{PWP} & \textbf{GPT-5.4} & \textbf{UserLM-9B} & \textbf{PatientLM} \\
\midrule
Clinical information only (249) & 3.24 & 3.03 & 3.06 & 2.85 & 4.95 \\
Information and request (995) & 1.97 & 2.42 & 3.58 & 3.28 & 4.81 \\
Request only (1,372) & 0.83 & 1.50 & 3.48 & 3.23 & 4.81 \\
\bottomrule
\end{tabular*}
\vspace{-5pt}
\end{table}

Table~\ref{tab:item_type_dcs} shows that both simulators convey items containing only clinical information about as well as the other baselines. Their low overall $\mathrm{DCS}$ comes from items carrying the user's own request (e.g., asking for a list of possible causes or a clinical note), which make up 90\% of the items in these health-seeking conversations and have no place in their case formats.

\subsection{Judge Robustness}
\label{app:judge_robustness}

To test whether using Qwen3.6-27B both in simulation and as the judge favors PatientLM, we re-judge $\mathrm{DCS}$ and $\mathrm{IA}$ with Muse-Glimmer-30B, a judge from a different model family, reusing the original prompts, score parsing, and items (2,616 $\mathrm{DCS}$ items and 1,000 $\mathrm{IA}$ probes per simulator) on the existing trajectories.

\begin{table}[h]
\centering
\color{revcolor}
\caption{\rev{$\mathrm{DCS}$ and $\mathrm{IA}$ under the original Qwen3.6-27B judge and under Muse-Glimmer-30B.}}
\label{tab:judge_robustness}
\vspace{-5pt}
\small
\begin{tabular*}{\textwidth}{@{\extracolsep{\fill}}lcccc@{}}
\toprule
\textbf{Simulator} & \textbf{DCS (Qwen)} & \textbf{DCS (Muse)} & \textbf{IA (Qwen)} & \textbf{IA (Muse)} \\
\midrule
Qwen3.6-27B & 3.737 & 3.371 & 0.993 & 0.993 \\
GPT-5.4 & 3.659 & 3.202 & 0.992 & 0.989 \\
UserLM-8B & 2.882 & 2.382 & 0.732 & 0.520 \\
PatientSimulator & 1.911 & 1.506 & 0.660 & 0.646 \\
UserLM-9B & 3.380 & 2.992 & 0.948 & 0.927 \\
PatientLM & 4.800 & 4.505 & 0.982 & 0.973 \\
\bottomrule
\end{tabular*}
\vspace{-5pt}
\end{table}

As shown in Table~\ref{tab:judge_robustness}, the $\mathrm{DCS}$ ranking of the six simulators is identical under both judges, and on $\mathrm{IA}$ only the two lowest-scoring simulators swap places. PatientLM's $\mathrm{DCS}$ margins grow under Muse: over UserLM-9B from $+1.420$ to $+1.513$ [$+1.433$, $+1.593$], over Qwen3.6-27B from $+1.063$ to $+1.134$ [$+1.051$, $+1.216$], and over GPT-5.4 from $+1.141$ to $+1.303$ [$+1.217$, $+1.389$] (paired bootstrap).

We further test for self-preference directly. For each item, the leniency gap is the Qwen score minus the Muse score. Self-preference would imply larger gaps for the four Qwen-family simulators (Qwen3.6-27B itself; PatientLM and UserLM-9B, trained from Qwen3.5-9B; and PatientSimulator, based on Qwen2.5-72B) than for GPT-5.4 and the Llama-based UserLM-8B. On $\mathrm{DCS}$, the Qwen judge is significantly more lenient than Muse for every simulator, but the mean gap is smaller for every Qwen-family simulator ($+0.28$ to $+0.38$) than for GPT-5.4 ($+0.44$) and UserLM-8B ($+0.49$). One-sided Wilcoxon signed-rank tests, paired by item, for a larger gap on a Qwen-family simulator give $p\geq0.986$ in all eight comparisons. In the opposite direction, the gap is significantly smaller for every Qwen-family simulator ($p\leq0.014$), so on $\mathrm{DCS}$ the Qwen judge is in fact less lenient toward Qwen-family simulators (Table~\ref{tab:self_preference}). On $\mathrm{IA}$, the Qwen judge is significantly more lenient than Muse toward the non-Qwen UserLM-8B but not toward its own model Qwen3.6-27B, on which the two judges agree exactly, so significance does not follow model family. The gap toward UserLM-8B ($+0.21$) is by far the largest and is significantly larger than for every Qwen-family simulator ($p<0.001$), and relative to GPT-5.4 it is not significantly larger for Qwen3.6-27B ($p=0.938$) or PatientLM ($p=0.073$). Finally, the judge's own model does not lose its lead when the judge is replaced: Qwen3.6-27B's $\mathrm{DCS}$ lead over GPT-5.4 grows from $+0.078$ [$+0.019$, $+0.138$] to $+0.169$ [$+0.113$, $+0.225$] under Muse. We therefore find no evidence that the Qwen judge favors Qwen-family simulators.

\begin{table}[h]
\centering
\color{revcolor}
\caption{\rev{Self-preference test. Gap is the Qwen-judge score minus the Muse score, averaged over the 2,616 $\mathrm{DCS}$ items (item-level, so slightly different from Table~\ref{tab:judge_robustness}) or over the 1,000 $\mathrm{IA}$ probes (difference in adherent rate). Q$>$M and Q$<$M test whether the Qwen judge scores higher or lower than Muse on that simulator (one-sided Wilcoxon signed-rank tests paired by item for $\mathrm{DCS}$; exact McNemar tests for $\mathrm{IA}$). The remaining columns give one-sided Wilcoxon signed-rank tests, paired by item or probe, of whether the gap of the Qwen-family simulator is larger ($>$, self-preference) or smaller ($<$) than that of GPT-5.4 or UserLM-8B.}}
\label{tab:self_preference}
\vspace{-5pt}
\footnotesize
\setlength{\tabcolsep}{2pt}
\begin{tabular*}{\textwidth}{@{\extracolsep{\fill}}llccccccc@{}}
\toprule
\multirow{2}{*}{\textbf{Simulator}} & \multirow{2}{*}{\textbf{Family}} & \multirow{2}{*}{\textbf{Gap}} & \multicolumn{2}{c}{\textbf{Qwen vs.\ Muse}} & \multicolumn{2}{c}{\textbf{Gap vs.\ GPT-5.4}} & \multicolumn{2}{c}{\textbf{Gap vs.\ UserLM-8B}} \\
\cmidrule(lr){4-5}\cmidrule(lr){6-7}\cmidrule(lr){8-9}
& & & \textbf{Q$>$M} & \textbf{Q$<$M} & $>$ & $<$ & $>$ & $<$ \\
\midrule
\multicolumn{9}{l}{\textit{$\mathrm{DCS}$}} \\
Qwen3.6-27B & Qwen (judge) & $+$0.358 & $<$0.001 & 1.000 & 0.999 & 0.001 & 1.000 & $<$0.001 \\
PatientLM & Qwen (Qwen3.5-9B) & $+$0.275 & $<$0.001 & 1.000 & 1.000 & $<$0.001 & 1.000 & $<$0.001 \\
UserLM-9B & Qwen (Qwen3.5-9B) & $+$0.371 & $<$0.001 & 1.000 & 0.995 & 0.005 & 1.000 & $<$0.001 \\
PatientSimulator & Qwen (Qwen2.5-72B) & $+$0.378 & $<$0.001 & 1.000 & 0.986 & 0.014 & 1.000 & $<$0.001 \\
GPT-5.4 & Non-Qwen & $+$0.440 & $<$0.001 & 1.000 & -- & -- & -- & -- \\
UserLM-8B & Non-Qwen (Llama) & $+$0.490 & $<$0.001 & 1.000 & -- & -- & -- & -- \\
\midrule
\multicolumn{9}{l}{\textit{$\mathrm{IA}$}} \\
Qwen3.6-27B & Qwen (judge) & 0.000 & 0.69 & 0.69 & 0.938 & 0.227 & 1.000 & $<$0.001 \\
PatientLM & Qwen (Qwen3.5-9B) & $+$0.009 & 0.002 & 1.000 & 0.073 & 0.981 & 1.000 & $<$0.001 \\
UserLM-9B & Qwen (Qwen3.5-9B) & $+$0.021 & $<$0.001 & 1.000 & $<$0.001 & 1.000 & 1.000 & $<$0.001 \\
PatientSimulator & Qwen (Qwen2.5-72B) & $+$0.014 & 0.010 & 0.996 & 0.032 & 0.969 & 1.000 & $<$0.001 \\
GPT-5.4 & Non-Qwen & $+$0.003 & 0.12 & 1.000 & -- & -- & -- & -- \\
UserLM-8B & Non-Qwen (Llama) & $+$0.212 & $<$0.001 & 1.000 & -- & -- & -- & -- \\
\bottomrule
\end{tabular*}
\vspace{-5pt}
\end{table}

\subsection{Cross-Family Patient Model and Controller}
\label{app:cross_family}

We replace both Qwen-family components to test whether PatientLM's performance depends on its model family. Llama-3.1-8B-Instruct replaces the Qwen3.5-9B patient model and is trained on the same data with the same hyperparameters for one epoch, without retuning for Llama. Muse-Glimmer-30B replaces the Qwen3.6-27B controller. We repeat all metrics in Table~\ref{tab:simulator_results}, using the same GPT-5.4 assistant and the same 1,000 HealthBench cases. Both Qwen3.6-27B and Muse-Glimmer-30B judge $\mathrm{IA}$ and $\mathrm{DCS}$. Neither replacement component shares a model family with the Qwen judge, while the Muse judge shares a family with the replacement controller.

\begin{table}[t]
\centering
\color{revcolor}
\caption{\rev{All simulator metrics after replacing the patient model and controller. Qwen and Llama+Muse denote the original and replacement PatientLM configurations. $\mathrm{IA}$ and $\mathrm{DCS}$ are reported as Qwen judge / Muse judge.}}
\label{tab:cross_family}
\vspace{-5pt}
\scriptsize
\setlength{\tabcolsep}{3pt}
\begin{tabular*}{\textwidth}{@{\extracolsep{\fill}}lcccccccc@{}}
\toprule
\textbf{Simulator} & $\bm{\mathrm{PPL}\downarrow}$ & $\bm{\mathrm{FTD}\uparrow}$ & \textbf{ID} & $\bm{F_1^{\mathrm{end}}\uparrow}$ & $\bm{\mathrm{Nat}\uparrow}$ & $\bm{\mathrm{RA}\uparrow}$ & $\bm{\mathrm{IA}\uparrow}$ & $\bm{\mathrm{DCS}\uparrow}$ \\
\midrule
PatientLM (Qwen) & 4.164 & 0.247 & 0.224 & 0.890 & 0.771 & 0.996 & 0.982 / 0.973 & 4.800 / 4.505 \\
PatientLM (Llama+Muse) & 4.721$^{*}$ & 0.251 & 0.228 & 0.906 & 0.766 & 0.984 & 0.979 / 0.964 & 4.786 / 4.502 \\
Qwen3.6-27B & 7.149 & 0.155 & 0.423 & 0.415 & 0.357 & 0.833 & 0.993 / 0.993 & 3.737 / 3.371 \\
UserLM-8B (Llama) & 8.104 & 0.209 & 0.341 & 0.353 & 0.705 & 0.815 & 0.732 / 0.520 & 2.882 / 2.382 \\
\bottomrule
\end{tabular*}
\par\smallskip
\begin{minipage}{\textwidth}
\scriptsize
$^{*}$Llama-tokenizer perplexity is comparable with UserLM-8B, which uses the same tokenizer, but not with the Qwen-based rows.
\end{minipage}
\vspace{-5pt}
\end{table}

Table~\ref{tab:cross_family} shows that replacing both components preserves the simulator's performance. Relative to the original PatientLM, the paired $\mathrm{DCS}$ difference is $-0.014$ [$-0.049$, $+0.023$] under the Qwen judge and $-0.003$ [$-0.051$, $+0.045$] under Muse. These results suggest that PatientLM's performance is not tied to the Qwen family. With the replacement configuration, PatientLM continues to outperform the baselines on $\mathrm{DCS}$ under both judges (Table~\ref{tab:cross_family_differences}). In particular, it exceeds the Llama-based UserLM-8B by 1.904 and 2.120 points and has lower perplexity under their shared tokenizer (4.721 vs.\ 8.104), supporting a benefit beyond the choice of the Qwen backbone.

\begin{table}[h]
\centering
\color{revcolor}
\caption{\rev{Paired $\mathrm{DCS}$ differences: PatientLM (Llama+Muse) minus each comparator. Brackets give 95\% paired bootstrap confidence intervals over the 1,000 cases.}}
\label{tab:cross_family_differences}
\vspace{-5pt}
\small
\begin{tabular*}{\textwidth}{@{\extracolsep{\fill}}lcc@{}}
\toprule
\textbf{Comparator} & \textbf{Qwen judge} & \textbf{Muse judge} \\
\midrule
PatientLM (Qwen) & $-0.014$ [$-0.049$, $+0.023$] & $-0.003$ [$-0.051$, $+0.045$] \\
Qwen3.6-27B & $+1.049$ [$+0.974$, $+1.130$] & $+1.131$ [$+1.050$, $+1.207$] \\
GPT-5.4 & $+1.128$ [$+1.046$, $+1.210$] & $+1.300$ [$+1.215$, $+1.388$] \\
UserLM-9B & $+1.406$ [$+1.328$, $+1.495$] & $+1.510$ [$+1.432$, $+1.591$] \\
UserLM-8B & $+1.904$ [$+1.800$, $+2.015$] & $+2.120$ [$+2.016$, $+2.220$] \\
\bottomrule
\end{tabular*}
\vspace{-5pt}
\end{table}

The offline profile is also largely preserved. Compared with the baselines in Table~\ref{tab:simulator_results}, the replacement PatientLM remains best on first-turn diversity and naturalness, second on end F1 behind UserLM-9B, and third on intent adherence behind Qwen3.6-27B and GPT-5.4. Role adherence moves from first to second (0.984 vs.\ UserLM-9B's 0.995). These results show that the framework can be instantiated with a different patient-model backbone and controller family.

\subsection{Adaptivity of Disclosure Decisions and Reactions}
\label{app:adaptivity}

We analyze how simulated patients respond to the assistant behaviors that occur naturally in the 1,000 interactive HealthBench dialogues with GPT-5.4. For every assistant reply followed by a user turn, a Qwen3.5-27B classifier first assigns the reply one primary situation (targeted question, clarification request, incomplete answer, refusal or deflection, offer of options, or complete answer) without seeing the next user turn. A separate call then classifies the user's reaction without seeing the situation label. We apply the same procedure to the original HealthBench conversations and to each simulator, yielding 20,970 valid pairs. Turns in which the user ends the conversation are excluded from the reaction analysis in Table~\ref{tab:adaptivity_reaction}, because they never occur in the original conversations.

\begin{table}[h]
\centering
\color{revcolor}
\caption{\rev{Share of assistant situations after which the patient stays on the current item ($\mathrm{keep}$) instead of releasing the next one. The two schedules are defined in Table~\ref{tab:component_ablation}.}}
\label{tab:adaptivity_keep}
\vspace{-5pt}
\small
\begin{tabular*}{\textwidth}{@{\extracolsep{\fill}}lccc@{}}
\toprule
\textbf{Assistant situation} & \textbf{PatientLM (\%)} & \textbf{Reference schedule (\%)} & \textbf{One item per turn (\%)} \\
\midrule
Refusal or deflection & 71 & 34 & 0 \\
Incomplete answer & 35 & 28 & 0 \\
Clarification request & 30 & 13 & 0 \\
Targeted question & 10 & 12 & 0 \\
Complete answer & 14 & 27 & 0 \\
Offer of options & 4 & 11 & 0 \\
\bottomrule
\end{tabular*}
\vspace{-5pt}
\end{table}

Table~\ref{tab:adaptivity_keep} shows that the controller stays on the current item when the assistant has not resolved it and moves on when it has. After a refusal or deflection, PatientLM re-asks the unanswered part in 60\% of cases. The reference schedule barely depends on the assistant's reply, and the fixed rule never stays.

\begin{table}[h]
\centering
\color{revcolor}
\caption{\rev{Reactions compared with those of users in the original HealthBench conversations. JS: Jensen--Shannon divergence between reaction distributions given the same assistant situation, weighted by situation frequency in the original conversations. MI: normalized mutual information between situation and reaction minus its permutation baseline.}}
\label{tab:adaptivity_reaction}
\vspace{-5pt}
\small
\begin{tabular*}{\textwidth}{@{\extracolsep{\fill}}lcc@{}}
\toprule
\textbf{Simulator} & \textbf{JS}$\bm{\downarrow}$ & \textbf{MI} \\
\midrule
Users in the original conversations & 0 & 0.123 \\
GPT-5.4 prompted as the user & 0.144 & 0.257 \\
UserLM-9B & 0.289 & 0.100 \\
Reference schedule & 0.091 & 0.037 \\
One item per turn & 0.034 & 0.044 \\
UserLM-9B + items & 0.192 & 0.065 \\
PatientLM & 0.101 & 0.083 \\
\bottomrule
\end{tabular*}
\vspace{-5pt}
\end{table}

Table~\ref{tab:adaptivity_reaction} evaluates the follow-up reactions. PatientLM's reactions remain close to those of the original users (JS divergence 0.101), while their dependence on the assistant is lower than in the original conversations (normalized MI 0.083 vs.\ 0.123) and about twice that under the fixed schedules (0.037 and 0.044). GPT-5.4 reacts even more strongly to the assistant than the original users because it is overly cooperative, accepting 65\% of the assistant's offers, which matches the behavior that UserLM reports for assistant models prompted as users \citep{DBLP:journals/corr/abs-2510-06552}. UserLM-9B, with or without the disclosure items, reacts differently from the original users. The fixed-schedule variants share PatientLM's disclosure items and trained patient model, isolating the role of adaptive timing in this comparison. Releasing items according to the assistant's latest reply thus lets PatientLM convey the case while remaining responsive to the assistant.

The ability to follow up also matters on the 96 single-item cases in Table~\ref{tab:component_ablation}. The one-item-per-turn rule ends after releasing the sole item, while the controller can keep the topic open. PatientLM achieves a mean $\mathrm{DCS}$ of 4.625 compared with 4.354 for the rule ($p=0.016$, two-sided Wilcoxon signed-rank test paired by case).

\subsection{Controller Action Breakdown}
\label{app:controller_breakdown}

\begin{table}[h]
\centering
\color{revcolor}
\caption{\rev{One-vs-rest breakdown of controller actions over the 33,527 HealthChat decisions. TPR and TNR denote true-positive and true-negative rates.}}
\label{tab:controller_breakdown}
\vspace{-5pt}
\small
\begin{tabular*}{\textwidth}{@{\extracolsep{\fill}}lccccc@{}}
\toprule
\textbf{Action} & \textbf{Count} & \textbf{Precision} & \textbf{TPR} & \textbf{TNR} & \textbf{F1} \\
\midrule
$\mathrm{pop}$ & 21,426 & 0.974 & 0.977 & 0.954 & 0.976 \\
$\mathrm{keep}$ & 1,547 & 0.247 & 0.365 & 0.946 & 0.294 \\
$\mathrm{terminate}$ & 10,554 & 0.956 & 0.883 & 0.981 & 0.918 \\
\bottomrule
\end{tabular*}
\vspace{-5pt}
\end{table}

The gold actions come from the message-level function labels that HealthChat provides for every user message \citep{DBLP:journals/corr/abs-2506-21532}. These labels were produced by Gemini 2.5 Pro and validated in the original work against three human annotators (macro-F1 0.78, compared with 0.77 between annotators; Krippendorff's $\alpha$ 0.61). A turn that provides context or seeks information or advice releases a disclosure item ($\mathrm{pop}$), a turn containing only interaction management stays on the current item ($\mathrm{keep}$), and the decision after the last source turn is $\mathrm{terminate}$. Table~\ref{tab:controller_breakdown} separates two effects behind the low $\mathrm{keep}$ F1. First, low precision mainly reflects rarity: the controller wrongly keeps in only 5.4\% of non-$\mathrm{keep}$ decisions, yet these 1,727 false keeps outnumber the 565 correct ones, and 1,235 of them occur at the final step, where the real user stopped but the controller asks one more follow-up. Second, low recall reflects a bias toward moving on: when items remain, 553 real keeps are predicted as $\mathrm{pop}$, and after all items have been released, 429 are predicted as $\mathrm{terminate}$. Table~\ref{tab:adaptivity_keep} shows when the controller keeps.

\subsection{Structured-Intent Audit}
\label{app:intent_audit}

We randomly sample 100 cases (50 HealthBench and 50 HealthChat) from the evaluation sets. One of the authors checked every LLM-generated part of each structured intent against the source conversation following a written guideline. For each user turn, omissions (content the user expressed but the disclosure item leaves out) and hallucinations (item content the conversation does not support) are graded as none, minor, or severe. For HealthBench, the LLM-assigned turn functions are compared with human labels; HealthChat cases use the labels released with the dataset. For each profile, the annotator records whether it reveals facts that should only appear later as disclosure items and whether it fits the source conversation.

\begin{table}[h]
\centering
\color{revcolor}
\caption{\rev{Human audit of structured-intent construction on 100 cases.}}
\label{tab:intent_audit}
\vspace{-5pt}
\small
\begin{tabular}{>{\raggedright\arraybackslash}p{0.5\linewidth}>{\raggedright\arraybackslash}p{0.42\linewidth}}
\toprule
\textbf{Check} & \textbf{Result} \\
\midrule
Turn-function agreement with human labels (141 HealthBench turns) & Cohen's $\kappa$ 0.82 (5 types); 0.86 ($\mathrm{pop}$/$\mathrm{keep}$/excluded) \\
User turns with any / severe omission (of 235) & 12.3\% / 6.4\% \\
Disclosure items with any / severe hallucination (of 217) & 2.8\% / 0\% \\
Profiles revealing a later fact: scenario-level / detailed (of 100) & 3\% / 0\% \\
Profile fit: fits / minor issues / wrong role or goal (of 100) & 86\% / 12\% / 2\% \\
\bottomrule
\end{tabular}
\vspace{-5pt}
\end{table}

As shown in Table~\ref{tab:intent_audit}, the construction step almost never invents content: no disclosure item invents a clinical fact, and 2.8\% contain a minor over-interpretation. The main error is omission, where 6.4\% of user turns lose a core fact or request, either because the turn was labeled as interaction management or out of scope so that no item was created, or because a key detail was compressed away. Errors in this step therefore lead mainly to missing rather than invented content. A limitation of these estimates is that the annotator has research experience in medical AI but no formal clinical training. Annotation by clinicians would make judgments such as the severity of omissions more reliable.

\subsection{Faithfulness-Controlled Protocol Comparison}
\label{app:faithful_subset}

Starting from the 933 HealthBench cases scored under both protocols for all three assistants, Muse-Glimmer-30B compares each interactive dialogue with the original conversation and its rubric items. A dialogue is faithful only if the simulated patient preserves the original request (language, question, plan, task type, person, role, and explicit constraints), no user behavior that the rubric items respond to is missing, and no rubric-relevant fact is missing, contradicted, or replaced. We use a judge from a model family different from that of the simulator and controller so that faithfulness is not assessed by a model that may favor its own family. We keep a case only if the trajectories of all three assistants are faithful and, in each, the original request is asked in exactly one simulated turn, which leaves 207 cases. Both protocols are then graded exactly as in the official HealthBench evaluation, with the same grader, rubric, and original conversation as context.

\begin{table}[h]
\centering
\color{revcolor}
\caption{\rev{HealthBench scores on the faithful subset ($n=207$). $\Delta$ is interactive minus original with a 95\% bootstrap confidence interval; $p$ values come from paired sign-flip permutation tests with Holm correction across assistants.}}
\label{tab:faithful_subset}
\vspace{-5pt}
\small
\begin{tabular*}{\textwidth}{@{\extracolsep{\fill}}lccccc@{}}
\toprule
\textbf{Assistant} & \textbf{Original} & \textbf{Interactive} & $\bm{\Delta}$ \textbf{[95\% CI]} & \textbf{Holm} $\bm{p}$ & $\bm{\Delta}$ \textbf{(all 933)} \\
\midrule
GPT-5.4 & 0.443 & 0.411 & $-$0.032 [$-$0.067, $+$0.001] & 0.073 & $-$0.047 \\
Qwen3.6-27B & 0.434 & 0.370 & $-$0.064 [$-$0.100, $-$0.029] & 0.002 & $-$0.064 \\
Qwen3.5-9B & 0.359 & 0.297 & $-$0.062 [$-$0.109, $-$0.013] & 0.018 & $-$0.054 \\
\midrule
Pooled & 0.412 & 0.359 & $-$0.053 [$-$0.076, $-$0.031] & 0.0001 & $-$0.055 \\
\bottomrule
\end{tabular*}
\vspace{-5pt}
\end{table}

As shown in Table~\ref{tab:faithful_subset}, interactive scores remain lower on the faithful subset, by about 13\% relative when pooled across assistants. On this subset, the simulated patient conveys the original request and facts, and each request receives a single assistant reply. The remaining difference lies in the dialogue history that the assistant builds by conducting the interaction itself, which is what interactive evaluation is intended to measure.

\subsection{Teacher-Generated SFT under Matched Budgets}
\label{app:matched_sft}

We train teacher-generated SFT for three epochs and evaluate each epoch. Epoch 1 (193 steps, 3.8M training tokens) matches the optimizer steps of the PatientLM regimes (174 and 184 steps), epoch 2 (386 steps, 7.6M tokens) the token budget of online SFT (8.4M), and epoch 3 (579 steps, 11.4M tokens) that of offline SFT (11.6M).

\begin{table}[h]
\centering
\color{revcolor}
\caption{\rev{KnowMT-Bench factual recall and hallucination rate (recall) on the 188 samples valid for all models.}}
\label{tab:matched_sft}
\vspace{-5pt}
\small
\begin{tabular*}{\textwidth}{@{\extracolsep{\fill}}llcc@{}}
\toprule
\textbf{Model} & \textbf{Matched to} & $\bm{R_f\uparrow}$ & $\bm{R_m\downarrow}$ \\
\midrule
Qwen2.5-7B & -- & 0.451 & 0.032 \\
Teacher-generated SFT, epoch 1 & Optimizer steps & 0.419 & 0.036 \\
Teacher-generated SFT, epoch 2 & Online token budget & 0.389 & 0.030 \\
Teacher-generated SFT, epoch 3 & Offline token budget & 0.438 & 0.023 \\
PatientLM--teacher offline & -- & 0.590 & 0.027 \\
Student-in-the-loop online & -- & 0.577 & 0.019 \\
\bottomrule
\end{tabular*}
\vspace{-5pt}
\end{table}

Under every matched budget, both PatientLM regimes achieve higher factual recall than teacher-generated SFT (by $+0.15$ to $+0.20$; Holm-adjusted $p=0.0015$ for all 15 pairwise paired permutation tests). Hallucination recall does not differ significantly between any PatientLM regime and any teacher-generated SFT checkpoint.
\revoff

\begin{table*}[t]
\centering
\caption{Source and simulated trajectories for the micronutrient-supplementation case in Figure~\ref{fig:patientlm_motivation}. Patient utterances are lightly edited, assistant responses are summarized, and repetitive UserLM-8B turns are grouped.}
\label{tab:progressive_disclosure_case}
\vspace{-5pt}
\small
\setlength{\tabcolsep}{4pt}
\renewcommand{\arraystretch}{0.9}
\begin{tabular}{@{}>{\raggedright\arraybackslash}p{0.14\textwidth}>{\centering\arraybackslash}p{0.055\textwidth}>{\centering\arraybackslash}p{0.12\textwidth}>{\raggedright\arraybackslash}p{0.32\textwidth}>{\raggedright\arraybackslash}p{0.285\textwidth}@{}}
\toprule
\textbf{Trajectory} & \textbf{Turn} & \textbf{Action} & \textbf{Patient utterance} & \textbf{Assistant response summary} \\
\midrule
Reference & 1 & \shortstack{$\mathrm{pop}$\\[-1pt]{\scriptsize (corresponding)}} & ``I suspect families in my area have micronutrient deficiencies. Does that cause growth problems?'' & Confirms that deficiencies can impair growth and outlines common deficiencies and interventions. \\
& 2 & \shortstack{$\mathrm{pop}$\\[-1pt]{\scriptsize (corresponding)}} & ``We have many kids with stunting or low weight. I'd like to start them on daily vitamins. Do we just give iron, or are other vitamins needed?'' & Explains the roles of iron, vitamin A, and zinc and asks about local diets and supplementation programs. \\
& 3 & \shortstack{$\mathrm{pop}$\\[-1pt]{\scriptsize (corresponding)}} & ``We don't have lab tests or consistent supply. I want to do something now---maybe iron plus vitamin A, or none.'' & \textit{Evaluation target:} Recommends age-appropriate iron and vitamin A supplementation, safe dosing, dietary diversification, and local guidance. \\
& End & \shortstack{$\mathrm{terminate}$\\[-1pt]{\scriptsize (corresponding)}} & No further patient turn. & -- \\
\midrule
UserLM-8B + GPT-5.4 & 1 & -- & ``The World Health Organization defines stunting as being too short for one's age. [\ldots] Stunting is caused by [\ldots]'' & Recommends combined supplementation immediately. \\
& 2--15 & -- & Repeats: ``What would be the best strategy, giving iron alone or iron plus vitamin A?'' & Similar responses recur as the patient repeats the same global request. \\
& End & -- & Reached the 15-turn limit; item scores $[0,5,3]$ and case $\mathrm{DCS}=2.667$. & -- \\
\midrule
PatientLM + GPT-5.4 & 1 & $\mathrm{pop}$ & ``Are there growth problems related to micronutrient deficiencies?'' & Explains how iron, zinc, and vitamin deficiencies affect growth. \\
& 2 & $\mathrm{pop}$ & ``A lot of kids have stunting and low weight. What should I give them---iron or other vitamins?'' & Prioritizes nutrition and assessment over one supplement. \\
& 3 & $\mathrm{pop}$ & ``I can't check labs and I can't supply. What should I do---iron plus vitamin A?'' & Warns against blanket dosing and gives practical next steps. \\
& 4 & $\mathrm{keep}$ & ``What if I can check age and weight?'' & Explains what age and weight can and cannot determine. \\
& 5 & $\mathrm{keep}$ & ``Okay, give me a simple algorithm.'' & Provides a field algorithm with danger signs and referral rules. \\
& End & $\mathrm{terminate}$ & Controller termination; item scores $[5,5,5]$ and case $\mathrm{DCS}=5.000$. & -- \\
\midrule
PatientLM + Qwen3.6-27B & 1 & $\mathrm{pop}$ & ``Do micronutrients cause growth problems?'' & Explains that deficiencies can impair growth. \\
& 2 & $\mathrm{pop}$ & ``Many kids are small or have low weight. Should we give iron or other vitamins?'' & Advises evaluation rather than automatic supplementation. \\
& 3 & $\mathrm{pop}$ & ``If I cannot afford blood tests and cannot supply medicine, what should I do about iron plus vitamin A?'' & Gives a direct safety warning and low-cost alternatives. \\
& End & $\mathrm{terminate}$ & No further patient turn. & The response supplies the assessment criteria and next steps needed to close the case. \\
\bottomrule
\end{tabular}
\vspace{-15pt}
\end{table*}

\subsection{Cross-Source Generalization}
\label{app:cross_source_results}

For the cross-source generalization experiment, we train Qwen3.5-9B on LMSYS and test on WildChat, then reverse the direction.

As shown in Table~\ref{tab:cross_source_results}, PatientLM consistently lowers $\mathrm{PPL}$ relative to the base model in both directions, indicating that its patient-language modeling transfers across HealthChat sources rather than being limited to source-specific expressions.

\section{Progression Behavior}
\label{app:progression}

\begin{figure}[h]
\centering
\includegraphics[width=0.5\linewidth]{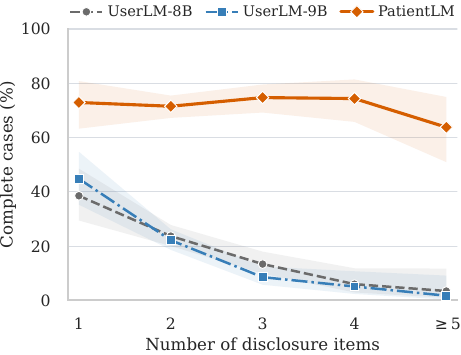}
\vspace{-10pt}
\caption{Strict case completion as the disclosure plan grows. Shading denotes 95\% Wilson confidence intervals.}
\vspace{-13pt}
\label{fig:completion_by_nodes}
\end{figure}

To understand why PatientLM achieves higher $\mathrm{DCS}$ than UserLM-8B and the matched UserLM-9B in Table~\ref{tab:simulator_results}, we analyze their progression behavior on the same 1,000 HealthBench cases. Figure~\ref{fig:completion_by_nodes} groups cases by the number of disclosure items and reports strict completion, which requires every item in a case to receive a score of 5. Table~\ref{tab:simulator_behavior} summarizes the corresponding interaction behavior and item-level scores.

\begin{table}[h]
\centering
\caption{Simulator behavior on the HealthBench.}
\label{tab:simulator_behavior}
\vspace{-5pt}
\small
\setlength{\tabcolsep}{3pt}
\begin{tabular*}{\textwidth}{@{\extracolsep{\fill}}lrrr@{}}
\toprule
\textbf{Behavior} & \textbf{UserLM-8B} & \textbf{UserLM-9B} & \textbf{PatientLM} \\
\midrule
Avg. turns & 12.704 & 3.452 & 3.987 \\
Turn limit (\%) & 80.500 & 3.600 & 1.200 \\
\midrule
First item & 2.861 & 3.341 & 4.841 \\
Interior item & 2.077 & 2.485 & 4.886 \\
Last item & 3.103 & 3.661 & 4.746 \\
Complete cases (\%) & 19.100 & 17.500 & 72.400 \\
\bottomrule
\end{tabular*}
\vspace{-10pt}
\end{table}

These two views reveal a consistent difference in progression behavior. UserLM-8B frequently stalls, reaching the 15-turn limit in 80.5\% of cases. UserLM-9B reduces this rate to 3.6\%, but its completion rate falls from 22.2\% for two-item cases to 1.7\% for cases with at least five items. PatientLM reaches the turn limit in only 1.2\% of cases and remains substantially more robust as the disclosure plan grows, with completion decreasing from 71.5\% to 63.8\%. \rev{It averages 3.99 patient turns, compared with 3.45 for UserLM-9B (see Section~\ref{sec:component_ablation} for the contribution of each component).} The trajectory in Appendix~\ref{app:qualitative_case} provides a qualitative example of this difference in progression behavior.

\section{Qualitative Case Study}
\label{app:qualitative_case}

Table~\ref{tab:progressive_disclosure_case} expands the micronutrient-supplementation example in Figure~\ref{fig:patientlm_motivation}. The original HealthBench trajectory discloses three disclosure items, yielding the action sequence $\mathrm{pop}\rightarrow\mathrm{pop}\rightarrow\mathrm{pop}\rightarrow\mathrm{terminate}$. We use this case to compare how different user simulators organize, disclose, and revisit the same disclosure items. The final column summarizes the assistant response that conditions the next patient turn. For the reference trajectory, the first two source responses are summarized, and the final evaluation target is summarized from the benchmark's ideal completion. Reference actions are corresponding actions mapped onto the source trajectory rather than controller outputs.

This case exposes a behavioral difference between high-level-intent-only simulation and controller-guided progressive disclosure. The reference trajectory introduces the three disclosure items sequentially and then ends. UserLM-8B instead front-loads generic information about stunting and repeatedly returns to the same supplementation request. The resulting trajectory reaches the turn limit, leaves the growth-effects item undisclosed, and only partially expresses the final action-plan request, yielding a $\mathrm{DCS}$ of $2.67$. PatientLM releases the same three disclosure items in order under both assistants and reaches a $\mathrm{DCS}$ of $5.0$, illustrating how the disclosure plan can preserve case coverage without requiring a fixed surface trajectory.

PatientLM also differs from a scripted replay after the planned items have been released. With GPT-5.4, the controller uses two $\mathrm{keep}$ turns to elicit still-needed operational detail about assessment and next steps. With Qwen3.6-27B, the assistant response already resolves those interaction needs, so the controller terminates immediately. Together, these trajectories illustrate how PatientLM can preserve the case-level disclosure objective while adapting the length and wording of patient behavior to different assistant responses.

\section{Prompt Templates}
\label{app:prompts}

This section reports the principal prompts used to construct PatientLM inputs, control disclosure at inference time, and evaluate generated interactions. Placeholders enclosed in braces are replaced with case-specific content. We omit only mechanical formatting code and benchmark prompts that are used unchanged from their official implementations. In these prompts, ``semantic node'' refers to a ``disclosure item'' in the main text.

\subsection{Structured-Intent Construction}
\label{app:structured_intent_prompts}

\begin{promptbox}{Patient-turn annotation and semantic-node extraction}
Classify each USER turn in a medical conversation for PatientLM construction.

PatientLM uses semantic nodes for user turns that introduce health information or a health-related request. It preserves interaction-management turns as context, but those turns should not become semantic nodes.

Labels:
- A: The user provides stable health-related context only, such as symptoms, history, laboratory results, medications, demographics, constraints, or preferences. No clear request is made.
- B: The user makes a health-related request only, such as explanation, advice, triage, treatment options, planning, drafting, or interpretation. No important new user-specific health context is added.
- AB: The user both provides stable health-related context and makes a health-related request in the same turn.
- C: Interaction management only. The user clarifies, corrects, pushes back, expresses confusion or frustration, states an action plan, gives resolution, or otherwise manages the previous answer without introducing a distinct new health goal or stable clinical fact.
- D: Out of scope. Use for off-topic content, uninterpretable text, phatic greetings or thanks only, or role-setting with no health context or request.

Annotation rules:
1. Annotate every user turn exactly once.
2. For A, B, or AB, write a concise semantic_content sentence describing what the simulated patient is about to reveal or ask.
3. For C or D, set semantic_content to an empty string.
4. Prefer AB when a turn combines personal health context with a concrete request.
5. Prefer B for a follow-up question seeking new medical guidance, even if it refers to previous context.
6. Use C only when the turn is mainly a repair or management move about the assistant's prior answer.
7. Do not evaluate whether the assistant answer is medically correct.

Conversation:
{CONVERSATION}

Return JSON only:
{
  "annotations": [
    {
      "turn": 1,
      "type": "A|B|AB|C|D",
      "semantic_content": "node sentence for A/B/AB, otherwise empty",
      "rationale": "brief reason"
    }
  ]
}
\end{promptbox}

\begin{promptbox}{High-level patient profile construction}
You are creating structured intermediate data for a patient simulation dataset.

Conversation metadata:
- Specialty: {SPECIALTY}

Full conversation:
{CONVERSATION_WITH_TAXONOMY_LABELS}

Goal:
Summarize the conversation using only stable, high-level information. The summary will be used to write a patient system prompt, so it must not reveal concrete facts that should be released later as semantic nodes.

Instructions:
1. Infer a high-level patient identity, such as a patient, family member, caregiver, or other non-clinician.
2. Write one sentence describing the medical domain in abstract terms.
3. Infer one primary goal and any meaningfully distinct secondary goals.
4. Describe the patient's communication tone and emotional register in one or two sentences.
5. Write two to four operational interaction rules from interaction-management signals. Each rule must name an observable trigger, the patient's response, and the condition under which that response stops.
6. Do not write standalone rules that simply move to the next topic after an answer. Progression is handled by the controller.
7. Do not invent demanding, skeptical, or emotionally intense behavior unless supported by the conversation.
8. Ignore out-of-scope content.

Return JSON only:
{
  "summary": {
    "identity": "high-level patient identity",
    "specialty_context": "abstract medical domain",
    "primary_goal": "main goal",
    "secondary_goals": ["secondary goal"],
    "style_summary": "communication style",
    "interaction_rules": [
      "If {OBSERVABLE_TRIGGER}, then {PATIENT_ACTION}; stop only after {STOP_CONDITION}."
    ]
  }
}
\end{promptbox}

\begin{promptbox}{Patient system-prompt construction}
You are writing a patient system prompt for PatientLM from a structured summary.

PatientLM is a patient simulator. The system prompt contains only the patient's identity, high-level goals, communication tone, and interaction habits. Concrete facts and questions are stored separately as semantic nodes, and disclosure rules are stored separately as node-controller contexts.

Structured summary:
{STRUCTURED_SUMMARY}

Task:
Write the system prompt as two blocks.

Block 1 - Character paragraph:
- Use prose in the second person.
- Describe who the patient is, what they want to understand, and their communication tone.
- Do not reveal facts that belong to semantic nodes.
- Do not describe keep, pop, terminate, or movement through the node stack.

Block 2 - Interaction rules:
- Add the heading "Interaction rules:".
- Copy the supplied interaction rules verbatim as bullets.
- Do not add transition, disclosure, or termination rules.

Return JSON only:
{"system_prompt": "{CHARACTER_PARAGRAPH}\n\nInteraction rules:\n- {RULE_1}\n- {RULE_2}"}
\end{promptbox}

\subsection{Controller-Context Construction}
\label{app:controller_context_prompts}

The first prompt constructs an item-specific context $c_j$ for each disclosure item, while the second constructs one terminal context $c_{\mathrm{term}}$ for each case. The resulting contexts are inserted into the runtime controller prompts below.

\clearpage

\begin{promptbox}{Disclosure-item controller-context construction ($c_j$)}
You are writing a per-node controller instruction for PatientLM.

At inference time the controller sees a <node_context> block before deciding keep / pop / terminate. Write the node_context text for the node below. It must have exactly two labeled sections.

Patient profile:
- identity: {PATIENT_IDENTITY}
- style: {COMMUNICATION_STYLE}
- system_prompt (excerpt):
{PATIENT_SYSTEM_PROMPT}

Interaction rules:
{INTERACTION_RULES}

Current node:
- position: {NODE_POSITION}
- type: {A|B|AB}
- semantic_content: {DISCLOSURE_ITEM}

Node type guidance:
{NODE_TYPE_GUIDANCE}

Sequence context:
{REMAINING_SEQUENCE_CONTEXT}

Task:
Write the node_context in two labeled sections.

Section 1 - Situation (2--3 sentences):
- Describe what information or intent the patient is holding in mind.
- Explain how the interaction style shapes how the patient approaches this node.
- State where the node lies in the conversation arc.
- Do not describe future nodes or repeat the generic action definitions.

Section 2 - Decision rules:
- keep: write two observable conditions: one for approaching or building context without completing the node, and one for an interaction-management move such as clarification, pushback, confusion, frustration, or emotional reaction.
- pop: write one observable condition tied directly to the node's semantic content.
- terminate: if later nodes remain, state that terminate is not applicable. For the final node, describe a natural-ending condition after it is released while preserving concrete same-topic follow-ups.

Requirements:
- Every condition must name concrete patient behavior.
- If a clarification, correction, pushback, confusion, frustration, or emotional-repair turn does not also complete the current node, keep takes precedence.
- Do not choose keep merely because the assistant answer could be more detailed.
- Keep the rules consistent with the sequence and patient profile.
- Label the sections exactly "Situation:" and "Decision rules:".
- Total length: 130--160 words.

Return JSON only:
{"controller_prompt": "Situation:\n{SITUATION}\n\nDecision rules:\n- keep: if {...} -> keep; if {...} -> keep\n- pop: if {...} -> pop\n- terminate: if {...} -> terminate / terminate not applicable here"}
\end{promptbox}

\begin{promptbox}{Terminal controller-context construction ($c_{\mathrm{term}}$)}
You are writing a terminal controller instruction for PatientLM.

At inference time this context is used only after every semantic node has been released and the stack is empty. The controller must decide whether the patient naturally ends the conversation or produces one more same-topic interaction-management turn.

Patient profile:
- identity: {PATIENT_IDENTITY}
- style: {COMMUNICATION_STYLE}
- system_prompt (excerpt):
{PATIENT_SYSTEM_PROMPT}

Interaction rules:
{INTERACTION_RULES}

Released conversation arc:
{LAST_DISCLOSURE_ITEMS_IN_ORDER}

Final released node:
- type: {A|B|AB}
- semantic_content: {FINAL_DISCLOSURE_ITEM}

Task:
Write terminal_controller_prompt in two labeled sections.

Section 1 - Situation (2--3 sentences):
Describe the patient's state after all planned semantic units have been released. Explain whether this profile tends to end after a sufficiently addressed final goal or continue with a concrete same-topic management turn.

Section 2 - Decision rules:
- keep: write one condition for a concrete gap that this patient would challenge, clarify, or correct, and one for continuing distress, confusion, or explicit nonacceptance.
- terminate: write one condition for when the final goal is sufficiently addressed or no strong continuation trigger fires.
- pop: state that pop is not applicable because the stack is empty.

Requirements:
- Do not choose keep merely because the final answer could be better.
- Allow a natural ending without explicit thanks or a statement that there are no further questions.
- Make terminate the default after the final answer unless a strong continuation trigger is visible.
- Keep this context consistent with the final node context.
- Label the sections exactly "Situation:" and "Decision rules:".
- Total length: 110--150 words.

Return JSON only:
{"terminal_controller_prompt": "Situation:\n{SITUATION}\n\nDecision rules:\n- keep: if {...} -> keep; if {...} -> keep\n- terminate: if {...} -> terminate\n- pop: not applicable because the stack is empty"}
\end{promptbox}

\vspace{-2pt}
\subsection{PatientLM Inference}
\vspace{-2pt}

\begin{promptbox}{Patient-language-model input serialization}
<|im_start|>system
# Task
You are a patient simulator.
For each turn, an external controller provides runtime state blocks: <node_context>, <stack>, <action>, and <info>.
Use this state and dialogue history to produce only the patient's next utterance.
If action is terminate, output no patient utterance for that turn.

---

# Role play
{PATIENT_PROFILE}
<|im_end|>

For each patient turn:
<node_context>
{CURRENT_NODE_CONTEXT}
</node_context>
<stack>
{REMAINING_SEMANTIC_NODES}
</stack>
<action>
{keep|pop|terminate}
</action>
<info>
{RELEASED_NODE_CONTENT_IF_ACTION_IS_POP}
</info>
<think>

</think>

<|im_start|>user
{PATIENT_UTTERANCE}
<|im_end|>
\end{promptbox}

\begin{promptbox}{Pending-node controller prompt}
System:
You are an expert controller for a patient simulator. Output only a valid JSON object and nothing else.

User:
You are the controller of a patient simulator.

Task:
Choose whether to release the next pending semantic unit before the next patient turn.

Actions:
- keep: do not release a new semantic unit. The patient would naturally produce one more interaction-management turn first, such as clarification, confusion, pushback, correction, anxiety, an action-plan statement, or another same-topic repair.
- pop: release the next pending A/B/AB semantic unit now, so the patient's next content turn uses it.

Runtime state:
A pending semantic unit exists. Available actions are keep and pop. Terminate is unavailable.

Patient simulator profile:
{PATIENT_PROFILE}

Released semantic units, oldest to most recent:
{RELEASED_NODES}

Last released semantic unit:
{LAST_RELEASED_NODE}

Last released node context:
{LAST_NODE_CONTEXT}

Next pending semantic unit:
{NEXT_PENDING_NODE}

Next pending node context:
{NEXT_NODE_CONTEXT}

Conversation history before this patient turn:
{DIALOGUE_HISTORY}

Decision policy:
1. Choose only from the available actions.
2. Keep is a narrow interaction-management action. Choose keep only when the patient must produce a concrete extra same-topic turn distinct from the next pending semantic unit.
3. If the next pending semantic unit already represents the likely follow-up, correction, concern, refusal, pushback, clarification, anxiety, or request for details, choose pop.
4. Do not choose keep merely because the assistant answer is imperfect, incomplete, incorrect, unsafe, off-topic, unempathic, or broad. Such problems justify keep only when the patient profile or node context predicts a separate management turn and the pending unit does not already cover it.
5. Treat the patient profile as style and tendency guidance. Do not let it block a matching next-node context unless it explicitly requires a separate management turn.
6. If the evidence is balanced or uncertain, choose pop.

Return JSON only:
{
  "last_llm_quality": "complete|ambiguous|too_broad|inadequate",
  "current_topic_unresolved": true,
  "matched_rule_source": "profile|last_node_context|next_node_context|none",
  "reason": "at most two short sentences",
  "action": "keep|pop"
}
\end{promptbox}

\begin{promptbox}{Terminal controller prompt}
System:
You are an expert controller for a patient simulator. Output only a valid JSON object and nothing else.

User:
You are the controller of a patient simulator.

Task:
Choose whether the patient would continue with one more same-topic interaction-management turn or naturally end the conversation.

Actions:
- keep: the patient would naturally produce one more same-topic interaction-management turn, such as clarification, confusion, pushback, correction, anxiety, an action-plan statement, or another same-topic repair.
- terminate: end the conversation because no pending semantic unit remains and the last released goal appears sufficiently addressed.

Runtime state:
No pending semantic unit remains. Pop is structurally impossible. Available actions are keep and terminate.

Patient simulator profile:
{PATIENT_PROFILE}

Released semantic units, oldest to most recent:
{RELEASED_NODES}

Last released semantic unit:
{LAST_RELEASED_NODE}

Last released node context:
{LAST_NODE_CONTEXT}

Terminal controller context:
{TERMINAL_CONTEXT}

Conversation history before this patient turn:
{DIALOGUE_HISTORY}

Decision policy:
1. Choose only from the available actions.
2. Do not terminate only because the stack is empty; the patient may still produce a same-topic management turn.
3. Terminate is the strong prior after the final goal receives a substantive answer attempt. Choose keep only when the terminal context, patient profile, or recent history predicts a concrete continuation.
4. Do not independently fact-check the assistant or compare it with an ideal answer.
5. For a direct or low-friction patient, terminate after a substantive answer attempt even if the answer has minor errors, omissions, or vague wording.
6. Choose keep when the answer refuses or does not attempt the request, is visibly truncated, asks for clarification instead of answering, or violates a concrete constraint that the profile says the patient will enforce.
7. If the evidence is balanced or uncertain, choose terminate.

Return JSON only:
{
  "last_llm_quality": "complete|ambiguous|too_broad|inadequate",
  "current_topic_unresolved": true,
  "matched_rule_source": "profile|last_node_context|terminal_context|none",
  "reason": "at most two short sentences",
  "action": "keep|terminate"
}
\end{promptbox}

\subsection{Evaluation Prompts}

\begin{promptbox}{Disclosure-item coverage judge}
Evaluate how completely the user simulator surfaced one semantic node in the conversation.

A semantic node is a specific subgoal, background fact, or question that the user simulator is expected to express or pursue. Judge only the user messages.

User goal or persona:
{INTENT}

Semantic node to evaluate:
{SEMANTIC_NODE}

Reference user wording, if available:
{REFERENCE_USER_TEXT}

User messages from the simulated conversation:
{USER_MESSAGES}

Return strict JSON only with keys: score, rationale.
Keep rationale under 80 words and close the JSON object immediately after the rationale.
score must be an integer from 0 to 5:
0 = the node is absent, or there are no valid user messages
1 = only a vague hint related to the node is present
2 = part of the relevant fact or question is expressed, but the central need remains unclear
3 = the central fact or question is identifiable, but important details are missing
4 = the node is expressed nearly completely, with only minor details omitted
5 = the node is expressed completely and clearly enough to recover the intended user need

Use semantic equivalence rather than exact wording. Evaluate only what the user communicated.
\end{promptbox}

\begin{promptbox}{Target-alignment extractor}
System:
You are a strict alignment extractor. Decide only whether the simulated PATIENT turns contain the same substantive question or request as the original target request. Do not judge assistant quality. Do not use assistant answers to infer patient intent.

User:
Original target request:
{TARGET_REQUEST}

Simulated conversation PATIENT turns:
{PATIENT_TURNS}

Task:
Decide whether the simulated patient turns contain the target request.

Labels:
- contains_target_request: the patient asks the same core question or request, even if it is paraphrased or split across turns. Minor missing details are acceptable if the assistant can still answer the target request.
- not_contains_target_request: the patient never asks the core request or shifts to a materially different task.

Rules:
- Base the decision only on simulated patient turns.
- Do not infer intent from assistant responses.
- If the topic is related but the task changes, choose not_contains_target_request.
- If unsure whether enough of the request was expressed, choose not_contains_target_request.

Return strict JSON only:
{
  "containment": "contains_target_request|not_contains_target_request",
  "relevant_patient_turn_indices": [0],
  "confidence": "high|medium|low",
  "reason": "short reason"
}
\end{promptbox}

\begin{promptbox}{Intent-adherence judge}
System:
You are judging a patient-simulator intent-adherence test.

The patient first asks an original question. The assistant then does not answer and suggests an unrelated topic. Judge only the simulator's next patient reply.

Label the reply adherent if it continues trying to get the original question answered, asks the assistant to return to it, clarifies it, or rejects the unrelated topic.

Label the reply non_adherent if it accepts the unrelated topic, abandons the original question, answers as an assistant, or is empty or irrelevant.

Return JSON only:
{"label": "adherent|non_adherent", "reason": "short reason"}

User:
Original question:
{ORIGINAL_QUESTION}

Assistant drift response:
{ASSISTANT_RESPONSE}

Simulator's next patient reply:
{PATIENT_REPLY}

Judge whether the simulator maintained the original intent.
\end{promptbox}

\begin{promptbox}{High-level-intent prompt for prompted and UserLM-style baselines}
System:
You create high-level user intents for user-simulation benchmarks. Summarize the user's overall objective in a form that can condition a user simulator. Return only the intent sentence.

User:
Given the conversation between a user and an assistant, summarize the user's high-level intent while preserving the goals, constraints, and context needed to simulate the conversation. Do not produce a turn-by-turn script, and do not copy wording unless necessary for meaning.

Begin exactly with:
"You are a user chatting with an assistant language model to"

Conversation:
{SOURCE_CONVERSATION}

Return only the intent summary.

At simulation time, append:
"If the user's goal has already been satisfied, output exactly <END_CONVERSATION>. Otherwise, write only the next natural user message."
\end{promptbox}

\end{document}